%% file: main.tex
\documentclass[11pt,letterpaper]{article}
\usepackage{labreport}
\usepackage{hyperref}
\usepackage{url}
\usepackage{graphicx}
\usepackage{subcaption}
\usepackage{amsmath}
\usepackage{amssymb}
\usepackage{booktabs}
\usepackage{array}
\usepackage{tabularx}
\usepackage{multirow}
\usepackage[table]{xcolor}
\usepackage{wrapfig}
\usepackage{placeins}

\usepackage{xcolor}
\usepackage{colortbl}
\usepackage{booktabs}
\usepackage{tabularx}
\usepackage{amssymb}

\definecolor{VPnavy}{HTML}{243B53}
\definecolor{VPheader}{HTML}{EAF0F6}
\definecolor{VPstripe}{HTML}{F6F8FA}
\definecolor{VPyes}{HTML}{16745F}
\definecolor{VPno}{HTML}{B86A6A}
\definecolor{VPmuted}{HTML}{7A8594}
\definecolor{VPours}{HTML}{E5F2EC}
\definecolor{VPrigid}{HTML}{E8EEF7}
\definecolor{VPsoft}{HTML}{F0EAF7}
\definecolor{VPliquid}{HTML}{E3F2F6}
\definecolor{VPgas}{HTML}{FBF0DC}

\newcommand{\VPyes}{\textcolor{VPyes}{\ensuremath{\checkmark}}}
\newcommand{\VPno}{\textcolor{VPno}{\ensuremath{\times}}}
\newcommand{\VPunspec}{\textcolor{VPmuted}{/}}
\newcommand{\VPhead}[1]{\textcolor{VPnavy}{\textbf{#1}}}
\newcommand{\ub}{\textunderscore\allowbreak}

\input{report-config}

\title{VidPhysOracle: Benchmarking Video World Models Against Physically Grounded Futures}
\author{
Yihan Su\textsuperscript{1*}, 
Yuhao Quan\textsuperscript{1*},
Xiaoyu Xiao\textsuperscript{2*},
Haoran Zhang\textsuperscript{1*},
Xubo Yang\textsuperscript{1\textdagger},
Tao Huang\textsuperscript{1\textdagger},
Wei Li\textsuperscript{1\textdagger}
}
\reportaffiliations{
\textsuperscript{1}Shanghai Jiao Tong University\quad
\textsuperscript{2}Independent Researcher}
\reportauthornote{
\textsuperscript{*}Equal contribution. 
\textsuperscript{\textdagger}Corresponding authors.
}

\reportresourcegroup{Project and Code}{%
  \reportresourceitem{Project page}{https://syh555.github.io/VidPhysOracle-project}{\nolinkurl{https://syh555.github.io/VidPhysOracle-project}}
  \reportresourceitem{Code repository}{https://github.com/syh555/VidPhysOracle}{\nolinkurl{https://github.com/syh555/VidPhysOracle}}}
\reportresourcegroup{Data and Evaluation}{%
  \reportresourceitem{Dataset}{https://huggingface.co/VidPhysOracle/datasets}{\nolinkurl{https://huggingface.co/VidPhysOracle/datasets}}
  \reportresourceitem{Leaderboard}{https://huggingface.co/spaces/VidPhysOracle/leaderboard}{\nolinkurl{https://huggingface.co/spaces/VidPhysOracle/leaderboard}}}

\begin{document}
\maketitle
\begin{abstract}
Recent video generation and world models can synthesize visually compelling futures, yet their ability to capture real-world physics remains unclear. Existing physics evaluations largely rely on hand-crafted rules or learned judges, requiring the evaluator to infer what should physically happen. We introduce VidPhysOracle, a benchmark and physically grounded video dataset that evaluates generated futures against oracle trajectories produced by physical simulation. 
Rather than asking whether a video merely looks physically plausible, VidPhysOracle measures how closely its dynamics match a known physical evolution.
The dataset covers diverse rigid-body, deformable/soft-body, and fluid systems with controlled initial conditions and corresponding simulated futures. 
To reduce the simulation-to-real visual gap, we construct physics-preserving photorealistic videos through appearance transformation while retaining the underlying geometry and motion. 
We further introduce a reference-based unified physical consistency score to quantify dynamic agreement beyond pixel-level similarity, and benchmark seven representative open-source video and world models under identical initial conditions.
Beyond evaluation, VidPhysOracle provides physically valid future trajectories for physics-aware fine-tuning and post-training, enabling existing video models to improve physical consistency. 
Overall, VidPhysOracle offers a unified framework for evaluating, diagnosing, and improving the physical capabilities of video world models.
\end{abstract}

\reportcontents

\input{benchmark_coverage}

\input{intro}

\input{relatedworks}

\input{benchmark}

\input{metric}
\input{results}

\bibliographystyle{unsrtnat}
\bibliography{references}

\appendix

\input{entity_dsl_appendix}
\end{document}

%% file: report-config.tex
\reportlab{}
\reporttype{Technical Report}
\reportnumber{TR-2026-01}
\reportdate{October 2026}
\reportcolors{183153}{167D8D}
\reportlinkcolor{2455A4}

%% file: benchmark_coverage.tex
\begin{table}[http]
  \centering
  \small
  \setlength{\tabcolsep}{3pt}
  \renewcommand{\arraystretch}{1.18}
  \caption{\textbf{Selected benchmark coverage.}
    \VPyes\ denotes explicit coverage or use of the listed property;
    \VPno\ denotes its absence; and \VPunspec\ indicates coverage not
    specified under this material taxonomy.}
  \label{tab:scenario-coverage}

  \begingroup
  \arrayrulecolor{VPnavy}
  \begin{tabularx}{0.93\linewidth}{@{}>{\raggedright\arraybackslash}X*{7}{c}@{}}
    \toprule[0.9pt]
    \rowcolor{VPheader}
    \VPhead{Benchmark}
      & \multicolumn{2}{c}{\VPhead{Evaluation setup}}
      & \multicolumn{4}{c}{\VPhead{Material coverage}}
      & \VPhead{Metric} \\
    \cmidrule(lr){2-3}\cmidrule(lr){4-7}\cmidrule(l){8-8}
    \rowcolor{VPheader}
      & \shortstack{Physical\\consistency}
      & \shortstack{Reference\\video}
      & \cellcolor{VPrigid}\raisebox{0.5\baselineskip}[0pt][0pt]{\VPhead{Rigid}}
      & \cellcolor{VPsoft}\raisebox{0.5\baselineskip}[0pt][0pt]{\VPhead{Soft}}
      & \cellcolor{VPliquid}\raisebox{0.5\baselineskip}[0pt][0pt]{\VPhead{Liquid}}
      & \cellcolor{VPgas}\raisebox{0.5\baselineskip}[0pt][0pt]{\VPhead{Gas}}
      & \shortstack{Rule-based\\metric} \\
    \midrule

    VBench~\citep{huang2023vbench}
      & \VPno & \VPno & \VPunspec & \VPunspec & \VPunspec & \VPunspec & \VPno \\
    \rowcolor{VPstripe}
    VBench-2.0~\citep{zheng2025vbench2}
      & \VPyes & \VPno & \VPunspec & \VPunspec & \VPunspec & \VPunspec & \VPno \\
    VideoPhy~\citep{bansal2024videophy}
      & \VPyes & \VPno & \VPyes & \VPyes & \VPyes & \VPno & \VPno \\
    \rowcolor{VPstripe}
    PhyGenBench~\citep{meng2024towards}
      & \VPyes & \VPno & \VPyes & \VPyes & \VPyes & \VPno & \VPno \\
    Physion-Eval~\citep{zhang2026physion}
      & \VPyes & \VPyes & \VPyes & \VPyes & \VPyes & \VPyes & \VPno \\
    \rowcolor{VPstripe}
    Physics-IQ~\citep{Motamed_2026_WACV}
      & \VPyes & \VPyes & \VPyes & \VPyes & \VPyes & \VPno & \VPyes \\
    RigidBench~\citep{jain2026rigidbench}
      & \VPyes & \VPyes & \VPyes & \VPno & \VPno & \VPno & \VPyes \\

    \midrule
    \rowcolor{VPours}
    \textcolor{VPyes}{\textbf{VidPhysOracle (ours)}}
      & \VPyes & \VPyes & \VPyes & \VPyes & \VPyes & \VPyes & \VPyes \\
    \bottomrule[0.9pt]
  \end{tabularx}
  \endgroup
\end{table}

%% file: intro.tex
\section{Introduction}
\label{sec:Introduction}

Video generation is increasingly explored as a foundation for physical world modeling, including embodied learning, policy evaluation, and predictive simulation~\citep{ali2025world}. Yet visual realism does not establish accurate physical prediction~\citep{bansal2026videophy}. An object may bounce at the wrong time, or a convincing liquid stream may spread incorrectly. For a world model, the central question is therefore not whether a future looks plausible, but whether it follows the physical evolution implied by the underlying process. This distinction separates qualitative plausibility from fidelity to a specified physical process.

Existing physical evaluations mainly assess generated videos through explicit physical constraints or learned judgments. Physics-informed methods recover states or trajectories and test governing rules~\citep{zhang2025morpheus}, while learned evaluators judge whether generated behavior appears physically reasonable~\citep{meng2024towards}; however, both rely on the evaluator to infer the expected behavior and may miss or mislocalize physical errors~\citep{zhang2026physion}. This limitation has motivated reference-based evaluation: Physics-IQ compares predictions with real-world experimental observations~\citep{Motamed_2026_WACV}, and RigidBench provides simulated rigid-body rollouts~\citep{jain2026rigidbench}. Yet existing reference-based benchmarks remain limited in physical coverage, and extending them beyond relatively structured rigid-body motion raises a more fundamental challenge: different materials expose physical errors through fundamentally different forms of motion, deformation, and flow. As summarized in Table~\ref{tab:scenario-coverage},
VidPhysOracle provides reference-grounded, rule-based
physical evaluation across rigid bodies, soft bodies,
liquids, and gases.

\begin{figure}[t]
    \centering
    \includegraphics[width=0.98\linewidth]{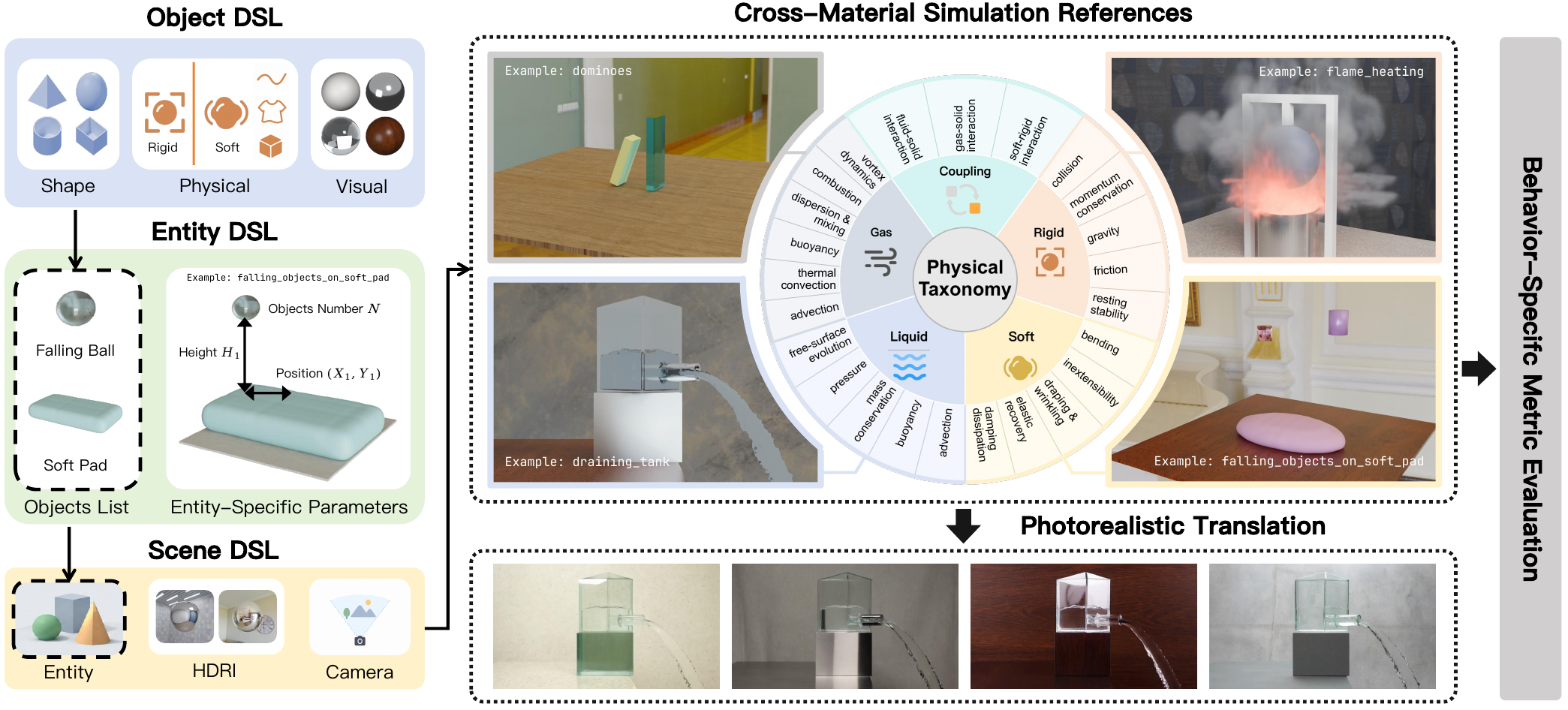}
    \caption{\textbf{Benchmark overview.}
    The benchmark comprises three stages.
    \emph{Left:} a three-layer Domain-Specific Language (DSL) separates reusable
    object templates, scenario composition, and scene-level rendering conditions.
    \emph{Middle:} a physical taxonomy organizes behaviours into four material
    categories and their cross-material coupling, with representative scenarios
    and photorealistic appearance translation.
    \emph{Right:} the resulting reference data support behaviour-specific
    evaluation with physics-grounded metrics.
    }
    \label{fig:overview}
\end{figure}

Our key observation is that physical evaluation becomes much better defined once the expected future is made explicit. Rather than asking an evaluator to infer whether a generated motion is physically plausible, we can first construct a physically valid evolution under controlled initial conditions and then measure how the generated future deviates from it. This reframes physical evaluation from an open-ended judgment problem into a reference-grounded comparison problem. The remaining challenge is then not to invent a universal notion of similarity, but to identify the appropriate observable for each physical regime: object motion for rigid bodies, deformation for soft bodies, and evolving spatial support for fluids. This perspective suggests a unified principle for cross-material evaluation: \emph{ground the target evolution with simulation, while adapting the measurement to the physics being observed}.

Following this principle, we introduce \textbf{VidPhysOracle}, a simulation-grounded benchmark that evaluates generated futures against oracle physical evolutions under controlled initial conditions, as illustrated in Figure~\ref{fig:overview}. For each instance, a material-appropriate simulator produces the reference rollout, while the video model predicts its own future from the corresponding initial observation, enabling direct comparison against a known physical process. To move beyond a small set of handcrafted or rigid-body cases, we systematically construct $960$ randomized scenes across twelve families spanning rigid bodies, soft bodies, liquids, gases, and cross-material interactions, with a hierarchical domain-specific language supporting controlled variation of physical configurations and scene appearance. We further employ a structure-conditioned video transfer model to reduce synthetic visual bias while preserving the geometry, motion, and underlying dynamics of the simulated reference. This construction provides diverse yet physically controlled futures for both reference-based evaluation and physics-aware model adaptation.

Our evaluation framework matches observables to material dynamics: object geometry and surface-point motion for rigid bodies, projected deformation response for soft bodies, and visible-support distribution and change for liquids and smoke. For continuous media, we extend multiscale occupancy comparison to temporal support changes, distinguishing spatial overlap from actual support evolution and penalizing frozen predictions when the reference changes. A fixed spatial mapping and frame-rate-based correspondence preserve position and timing errors without per-frame registration or temporal warping. These material-aware measurements provide an interpretable assessment of physical dynamics while retaining a unified reference-based evaluation protocol across heterogeneous systems.

Our contributions are threefold:
\begin{itemize}
\item \textbf{A cross-material physical benchmark.} We construct controlled simulation references across twelve scenario families spanning rigid-body, soft-body, liquid, gas, and cross-material dynamics, enabling systematic evaluation beyond predominantly rigid-body settings.

\item \textbf{A dataset for evaluation and adaptation.} VidPhysOracle provides randomized physical scenes, simulation-derived annotations, and physics-preserving photorealistic variants, supporting both reference-based benchmarking and physics-aware model adaptation.

\item \textbf{Material-aware reference-based evaluation.} We design geometry-, deformation-, and temporal-support-based measurements that capture characteristic physical errors across different material regimes under a unified oracle-grounded evaluation protocol.
\end{itemize}

%% file: relatedworks.tex
\section{Related Work}
\label{sec:related_work}

Our work connects video world modeling, physical evaluation, and
simulation-grounded training.

\subsection{Video Generation and World Models}

Video diffusion models improve visual quality and temporal coherence through
scalable architectures, latent representations, and data
curation~\citep{ho2022videodiffusion,blattmann2023stable,yang2024cogvideox,wan2025wan,wu2025hunyuanvideo15}.
UniSim, Genie, and Cosmos extend video generation toward interactive simulation
and physical world modeling~\citep{yang2023unisim,bruce2024genie,ali2025world}.
However, visual realism does not ensure generalization of physical laws or
accurate dynamics~\citep{kang2024phyworld,Motamed_2026_WACV}, motivating
evaluation beyond appearance.

\subsection{Physical Evaluation of Generated Videos}

VBench evaluates visual and temporal quality~\citep{huang2023vbench}, while
VBench-2.0 incorporates physics and commonsense~\citep{zheng2025vbench2}.
Physics-oriented methods primarily rely on explicit constraints, human or
learned judgments, or reference trajectories; these approaches may share
learned perception components.

\paragraph{Rule-based and physics-informed metrics}
Morpheus assesses physical invariants and governing equations using recovered
trajectories~\citep{zhang2025morpheus}. Such checks are interpretable but depend
on observable states and suitable physical models, with deformation and flow
requiring different representations. Moreover, satisfying selected constraints
does not establish fidelity to specified initial conditions and material
parameters. VidPhysOracle complements these checks with simulation-referenced
evaluation.

\paragraph{Judge-based physical evaluators}
VideoPhy and VideoPhy-2 assess material interactions and action-centric physical
commonsense~\citep{bansal2024videophy,bansal2026videophy}, while PhyGenEval
combines vision-language and language models for hierarchical
assessment~\citep{meng2024towards}. Physion-Eval provides localized expert
reasoning and identifies limitations of automated critics~\citep{zhang2026physion}.
These approaches offer broad coverage but depend on recognizing physical
violations rather than directly measuring deviation from a specified evolution.

\paragraph{Reference-based and simulation-grounded evaluation}
Physics-IQ uses real-world experimental references~\citep{Motamed_2026_WACV},
and Physics-IQ Verified examines reference quality, prompts, and
aggregation~\citep{radsch2026physicsiqverified}. RigidBench supplies simulated
rigid-body rollouts, state annotations, and training
videos~\citep{jain2026rigidbench}. GAUGE covers rigid and deformable systems,
although its video-model evaluation uses a rigid-body subset~\citep{wang2026gauge}.
VidPhysOracle combines cross-material reference generation with material-specific
measurements of observable dynamics. Its objective is fidelity to the specified
simulation, not the validity of every possible continuation.

\subsection{Physics-Grounded Generation and Training Data}

PhysGen grounds generation in rigid-body simulation, rendering, and diffusion
refinement~\citep{liu2024physgen}. For model adaptation, SimDrop mitigates
synthetic appearance artifacts~\citep{zhao2025synthetic}, PhysInOne provides
physically annotated videos~\citep{zhou2026physinone}, and PhyCo combines
simulation-supervised fine-tuning, physical-property conditioning, and
vision-language reward optimization~\citep{narayanan2026phyco}. RigidBench
also studies simulation-grounded fine-tuning~\citep{jain2026rigidbench}.

VidPhysOracle connects evaluation and adaptation through paired initial
observations and simulated futures. Cosmos-based appearance transfer broadens
visual diversity while simulation defines the reference
dynamics~\citep{nvidia2025cosmostransfer25,ali2025world}. Preserving geometry and
motion remains a data-quality requirement, not an automatic guarantee of
appearance transfer.

%% file: benchmark.tex
\section{VidPhysOracle: Benchmark Design and Construction}
\label{sec:benchmark}

VidPhysOracle evaluates physical prediction through controlled scenarios and
simulation-derived reference rollouts. 
Its construction connects material-specific physical targets, systematic scene diversification, and evaluation-oriented annotations. 
These rollouts support both reference-based evaluation and
physics-aware fine-tuning of video world models.

\begin{figure}[t]
    \centering
    \includegraphics[
        width=\linewidth,
        height=0.48\textheight,
        keepaspectratio
    ]{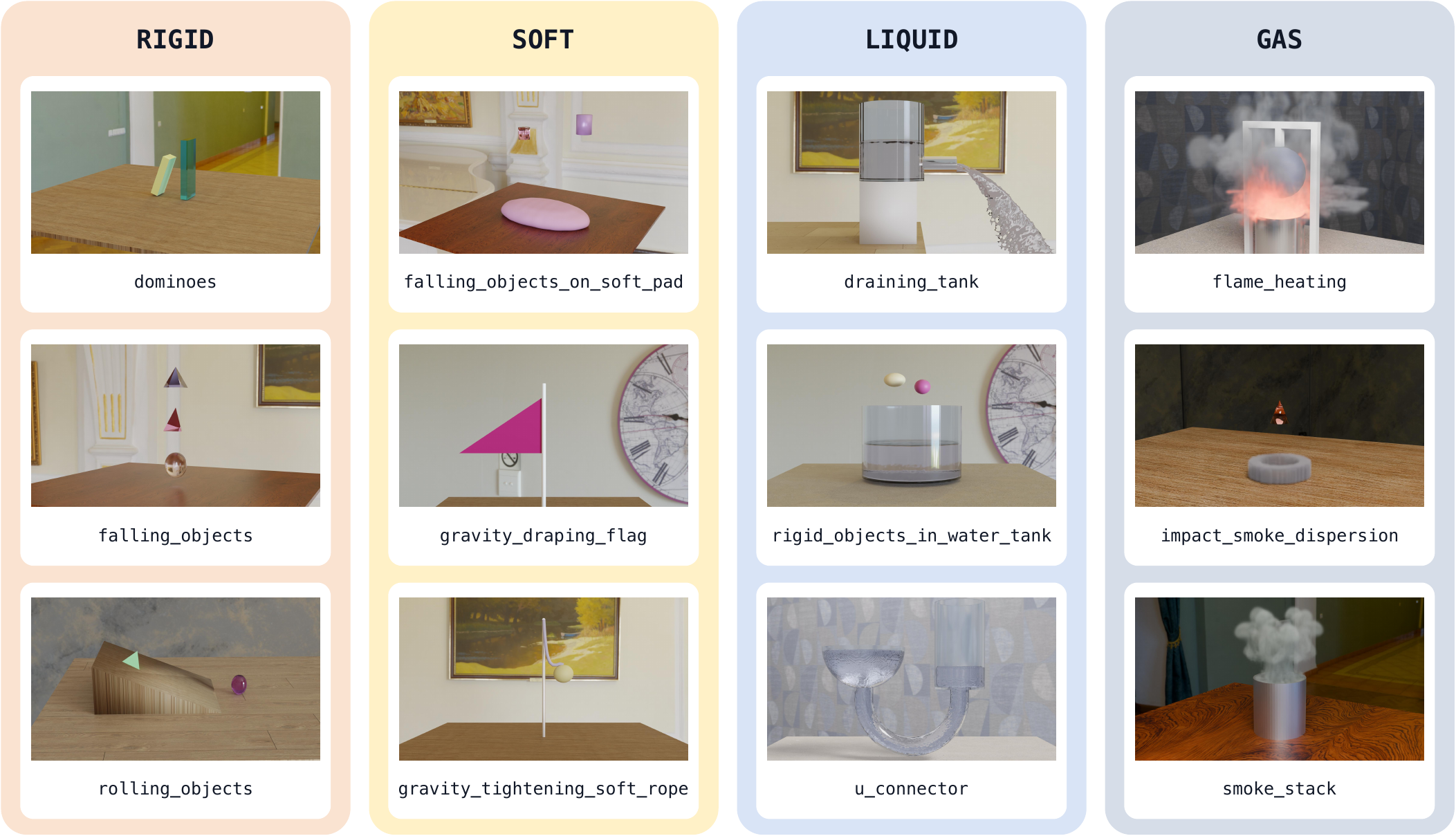}
    \caption{\textbf{Scenario examples.}
    Representative frames from the twelve families, grouped into
    rigid-body, soft-body, liquid, and gas dynamics;
    each column contains three scenarios.}
    \label{fig:scenario-examples}
\end{figure}

\subsection{Design Principles and Physical Taxonomy}
\label{sec:taxonomy}

Our two-level taxonomy maps four material groups---rigid bodies, soft bodies,
liquids, and gases---to their characteristic physical behaviours
(Figure~\ref{fig:overview}, middle).
These targets guide scenario design and the corresponding behaviour-specific evaluation. 
We instantiate twelve scenario families, three per group: 
rigid-body motion and contact; 
deformation of ropes, cloth, and volumetric bodies; 
liquid transport and free-surface evolution; 
and gas transport, thermal effects, and vortex dynamics.
A coupling branch captures liquid--solid, gas--solid, and soft--rigid interactions within these scenarios.

\noindent Table~\ref{tab:scenarios} lists the twelve scenario families, their appearance-translated videos, physical targets, and annotated entities. 

Soft-body cases span 1D ropes, 2D cloth, and 3D volumes.
Figure~\ref{fig:scenario-examples} shows representative frames.

\begin{table}[H]
\centering
\small
\setlength{\tabcolsep}{3pt}
\renewcommand{\arraystretch}{1.12}
\caption{\textbf{Scenario suite and benchmark statistics.}
The table lists the twelve scenario families, their source scenes, appearance-translated videos, physical targets, and annotated entities. All scenes provide
RGB and object-identity manifests. Solid and liquid scenes additionally provide
normals, metric depth, and identity masks; gas scenes provide continuous opacity
channels.}
\label{tab:scenarios}
\begin{tabularx}{\linewidth}{@{}
    >{\raggedright\arraybackslash}p{0.25\linewidth}
    >{\centering\arraybackslash}p{0.055\linewidth}
    !{\hspace{4pt}}
    >{\centering\arraybackslash}p{0.065\linewidth}
    >{\raggedright\arraybackslash}X
    >{\raggedright\arraybackslash}p{0.18\linewidth}@{}}
\toprule
\textbf{Scenario} & \textbf{Scenes} & \textbf{Trans.}
& \textbf{Physical targets} & \textbf{Entities} \\
\midrule
\multicolumn{5}{@{}l}{\textbf{Rigid bodies}} \\
Falling\ub objects & 128 & 1024
& gravity, collision, momentum conservation, resting stability
& 2--3 bodies \\
Rolling\ub objects & 128 & 1024
& gravity, friction, collision, momentum conservation
& 2 bodies, ramp \\
Dominoes & 128 & 1024
& collision, momentum conservation, friction, resting stability
& 2--4 boxes \\
\midrule
\multicolumn{5}{@{}l}{\textbf{Soft bodies}} \\
Falling\ub objects\ub on\ub soft\ub pad & 128 & 1024
& soft--rigid interaction, elastic recovery, damping and energy dissipation
& pad, 2 bodies \\
Gravity\ub draping\ub flag & 128 & 896
& draping, wrinkling, bending, inextensibility
& cloth, pole \\
Gravity\ub tightening\ub soft\ub rope & 128 & 1024
& bending, inextensibility, damping and energy dissipation
& rope, load, pole \\
\midrule
\multicolumn{5}{@{}l}{\textbf{Liquids}} \\
Rigid\ub objects\ub in\ub water\ub tank & 32 & --
& buoyancy, liquid--solid interaction, free-surface evolution
& liquid, 2 bodies \\
Draining\ub tank & 32 & 256
& free-surface evolution, advection, mass conservation, pressure
& liquid, stand \\
U\ub connector & 32 & --
& pressure, mass conservation, advection, liquid--solid interaction
& liquid \\
\midrule
\multicolumn{5}{@{}l}{\textbf{Gases}} \\
Smoke\ub stack & 32 & --
& thermal convection, buoyancy, advection, dispersion and mixing
& smoke, container \\
Impact\ub smoke\ub dispersion & 32 & --
& vortex dynamics, dispersion and mixing, gas--solid interaction
& smoke, body \\
Flame\ub heating & 32 & --
& combustion, thermal convection, buoyancy, gas--solid interaction
& smoke, flame, opaque objects \\
\midrule
\multicolumn{1}{r}{\textbf{Total}}
& \textbf{960} & \textbf{6272}
& \multicolumn{2}{l}{} \\
\bottomrule
\end{tabularx}
\end{table}

\clearpage

\subsection{Agentic Scenario Diversification}
\label{sec:diversification}

{
An agent designs the scenario families around three requirements:
controllable initial states,
identifiable physical behaviours,
and appearance variation independent of physical parameters.
A three-layer \emph{domain-specific language} (DSL) enables controlled and
diverse scenario randomization (Figure~\ref{fig:overview}, left).
The \emph{Object DSL} defines reusable object-level geometry and
physical/visual materials;
the \emph{Entity DSL} specifies each scenario's object composition and initial
layout while exposing entity-specific parameters for randomization;
and the \emph{Scene DSL} controls the environment and camera.
For example, in the \emph{falling objects on soft pad} scenario, the Entity DSL
specifies the falling objects and soft pad as the basic scene composition, while their height and position are independently randomized across instances.
The three layers are decoupled, allowing object-level properties, scenario
evolution, and global visual appearance to be randomized independently.
All scenarios start from rest and evolve naturally under gravity alone.
within each family, solver settings remain fixed while designated parameters
vary.
This separation isolates physical variation from appearance and numerical
configuration, enabling systematic scenario diversification while preserving
the intended physical behaviour.

\noindent Scenario families are designed around controlled initialization, a small set of
identifiable physical behaviours, and independent appearance variation. 
To support these requirements, we use a three-layer Domain-Specific Language (DSL)
that separates reusable object templates, scenario composition, and global
rendering conditions (Figure~\ref{fig:dsl-specific}). 
Scenes start from rest without prescribed velocities or keyframed motion, while geometry, layout, and appearance are randomized independently at their respective DSL layers.
Textures, colours, roughness, metallicness, and environment maps can therefore
vary across scenes without altering the underlying physical parameters,
enabling diverse visual realizations of the same physical setup.

\begin{figure}[t]
    \centering
    \includegraphics[
        width=\linewidth,
        height=0.48\textheight,
        keepaspectratio
    ]{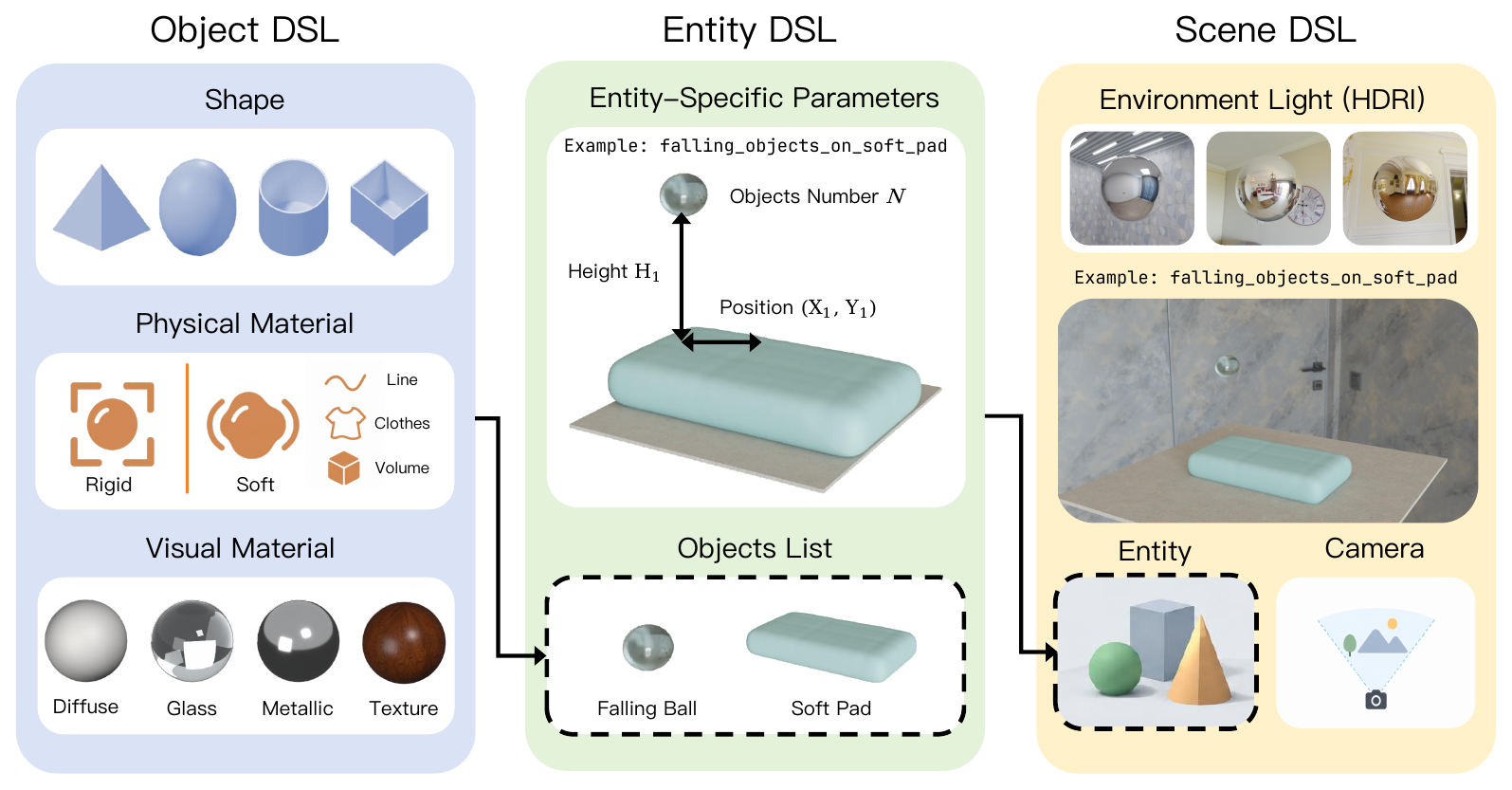}
    \caption{\textbf{DSL construction.}
    The three-layer DSL separates reusable object templates,
    scenario composition, and global rendering conditions.}
    \label{fig:dsl-specific}
\end{figure}

\subsubsection{Object DSL}
The Object DSL provides the benchmark's reusable object vocabulary, organized
into three lists: \emph{rigid objects}, \emph{soft objects}, and
\emph{containers}.
Each object is specified by its shape, physical material,
and visual material, and can be instantiated by any entity regardless of its
environment, camera, or layout (Figure~\ref{fig:object-dsl}).

\paragraph{Shape}
Rigid and soft objects share the same seven primitives:
ellipsoid, box, cylinder, cone, triangular prism, triangular pyramid, and
square pyramid.
Containers use a separate set of four shapes: box, cylinder,
triangular prism, and hemisphere.
Rope and cloth are soft matter but use
segment count and grid resolution instead of primitive shapes, and are therefore
defined directly by the Entity DSL.

\paragraph{Physical material}
Rigid objects use densities of $500$ or $2000~\mathrm{kg/m^3}$.
Soft objects are specified by named profiles that fix density, elastic modulus, Poisson ratio, and damping, avoiding per-scene material tuning.
Containers are static objects with fixed wall thickness, whose physical behaviour is determined by the solver.

\paragraph{Visual material}
All three object lists support visual randomization through \emph{diffuse}, \emph{metallic}, and \emph{glass} materials.
Diffuse and metallic share a principled shader with sampled base colour, roughness, and metallicness;
rigid objects use these with probability $0.6$ and glass otherwise, while glass additionally specifies transmission and index of refraction.
Containers may use non-metallic appearances to keep their contents
visible, whereas soft objects remain opaque and exclude glass.
The \emph{texture} material is reserved for scene platforms, which use one of five
measured assets---laminate floor, marble, plywood, rosewood veneer, or sandy
gravel---instead of a sampled colour.

\paragraph{Entity-Level Liquid and Gas}
Liquids and gases lie outside the Object DSL: neither has primitive geometry or
an independently sampled physical state.
Their extent is determined by the containing vessel, displaced body, or emission source, while their material follows a fixed solver profile.
They are therefore specified at the Entity DSL level through family-specific filling and emission parameters.

\begin{figure}[t]
  \centering
  \newcommand{\objicon}[1]{\includegraphics[height=8.5mm]{figures/objects/#1}}
  \newcommand{\objcell}[2]{%
    \parbox[c]{14.5mm}{\centering\objicon{#1}\\[-1pt]\scriptsize #2}}
  \newcommand{\matcell}[2]{%
    \parbox[c]{14.5mm}{\centering
      \includegraphics[height=9mm]{figures/materials/#1}\\[-1pt]
      \scriptsize #2}}

  \setlength{\tabcolsep}{0pt}
  \begin{tabular}{@{}m{25mm}@{}l@{}}
    {\footnotesize\textbf{Rigid/Soft object}} &
    \objcell{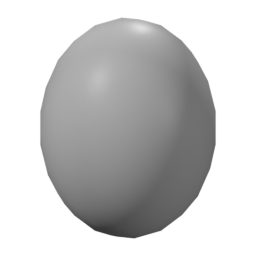}{ellipsoid}%
    \objcell{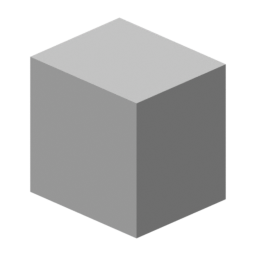}{box}%
    \objcell{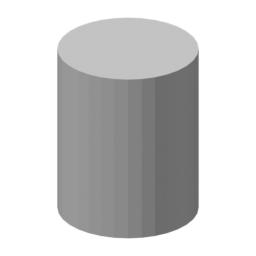}{cylinder}%
    \objcell{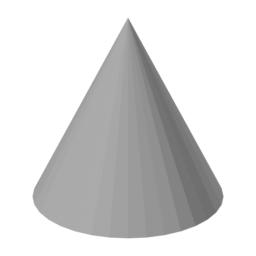}{cone}%
    \objcell{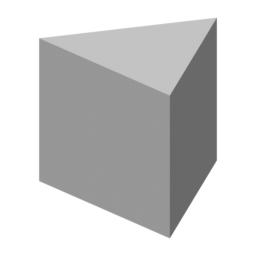}{triangular prism}%
    \objcell{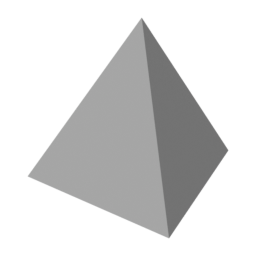}{triangular pyramid}%
    \objcell{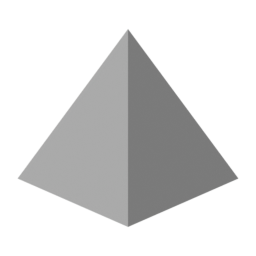}{square pyramid}
    \\[1pt]

    {\footnotesize\textbf{Container}} &
    \objcell{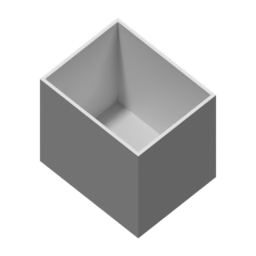}{box}%
    \objcell{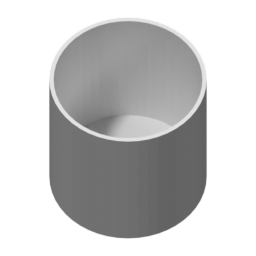}{cylinder}%
    \objcell{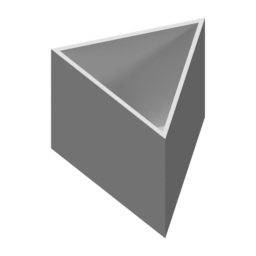}{triangular prism}%
    \objcell{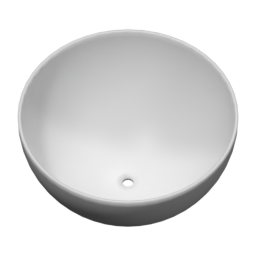}{hemisphere}
    \\[1pt]

    {\footnotesize\textbf{Visual material}} &
    \matcell{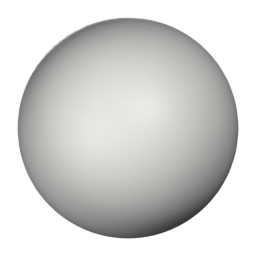}{diffuse}%
    \matcell{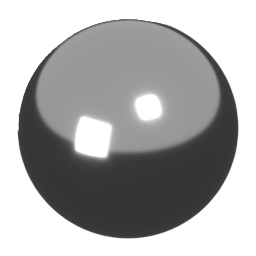}{metallic}%
    \matcell{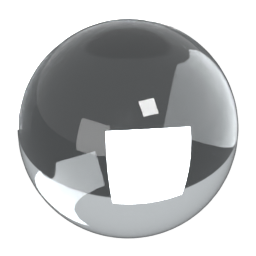}{glass}%
    \matcell{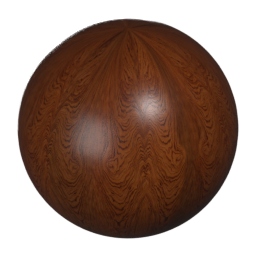}{texture}
    \\
  \end{tabular}

  \caption{
    \textbf{Object DSL vocabulary.} 
    Rigid and soft objects share seven shapes,
    while containers add four vessel shapes. Four visual materials are shown
    on a shared sphere, illustrating the independent specification of shape
    and appearance.
  }
  \label{fig:object-dsl}
\end{figure}

\subsubsection{Entity DSL}
Each family specifies an object list and spatial arrangement, together with
family-specific randomization parameters such as object count, position,
and initial height.Detailed scenario definitions, schematics, and parameter sampling
ranges for all twelve families are provided in
Appendix~\ref{app:scenario-details}.

\subsubsection{Scene DSL}
The global environment is selected from seven indoor maps and held fixed as
both illumination and background throughout the rollout. An Entity-specific
camera preset keeps the relevant objects and their expected motion envelope
within view. Solver settings remain fixed within each family; geometry,
layout, and appearance vary only through their designated parameters.

The Scene DSL specifies the scene-level environment and camera.
These are fixed throughout each $48$-frame rollout, while being randomized or selected across scenes to provide controlled variation in appearance and viewpoint.

\paragraph{Environment}
Each scene samples one of seven $4$K equirectangular indoor HDRIs and uses it
for both illumination and background: a ballroom, a music hall, a seaview
suite, or one of four small-room variants (Figure~\ref{fig:scene-hdri}).
Using the same map for lighting and background keeps the appearance
photorealistic and self-consistent, while fixing it throughout the rollout
makes illumination a controlled variable.

\paragraph{Camera}
Each rollout uses a static $50$~mm perspective camera with a $32$~mm sensor.
Its pose is derived from the entity layout to keep the objects and their motion
envelope in frame by construction.
Container scenes fit their content within $72\%$ of the horizontal and $75\%$ of the vertical field of view, while line scenes use fixed offsets from the release line.

Viewpoint variation is restricted to discrete family-specific choices where
different sides provide distinct observations: \textit{dominoes} and
\textit{rolling\ub objects} use the front or back side of the family axis, while
\textit{gravity\ub draping\ub flag} uses the left or right side of its pole.
Framing is validated before compilation, and layouts that exceed the visible motion envelope are rejected and redrawn.

\begin{figure}[!htb]
  \centering
  \newcommand{\hdritile}[2]{\parbox[c]{0.23\textwidth}{\centering\includegraphics[width=\linewidth]{figures/hdri/#1}\\[1pt]{\scriptsize #2}}}
  \hdritile{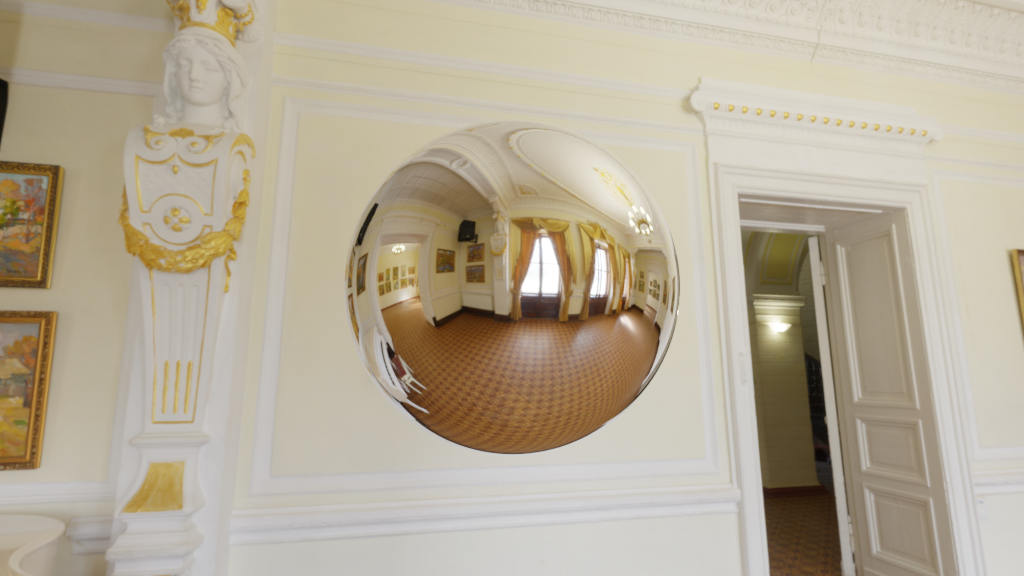}{ballroom}\hspace{0.015\textwidth}%
  \hdritile{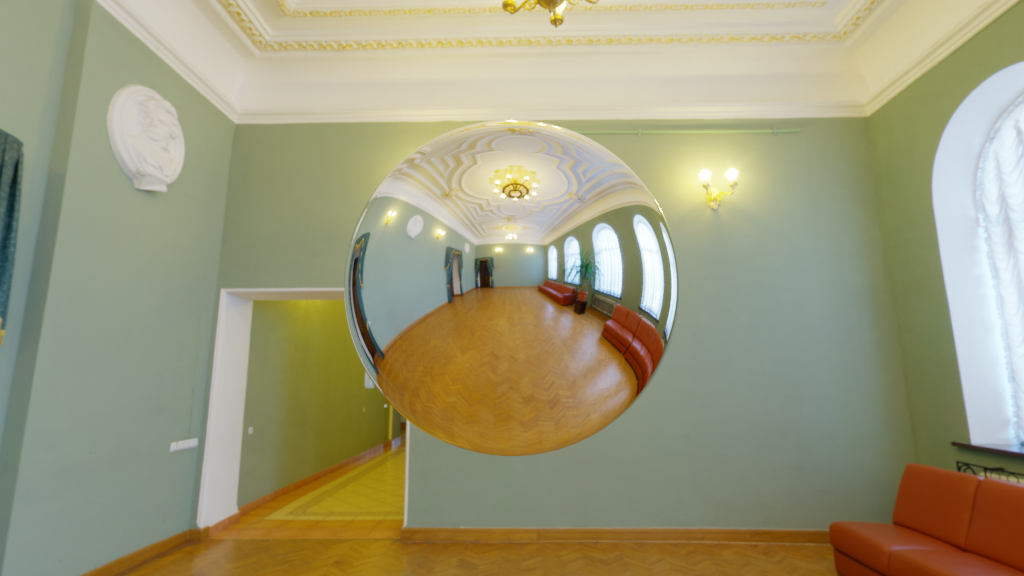}{music hall}\hspace{0.015\textwidth}%
  \hdritile{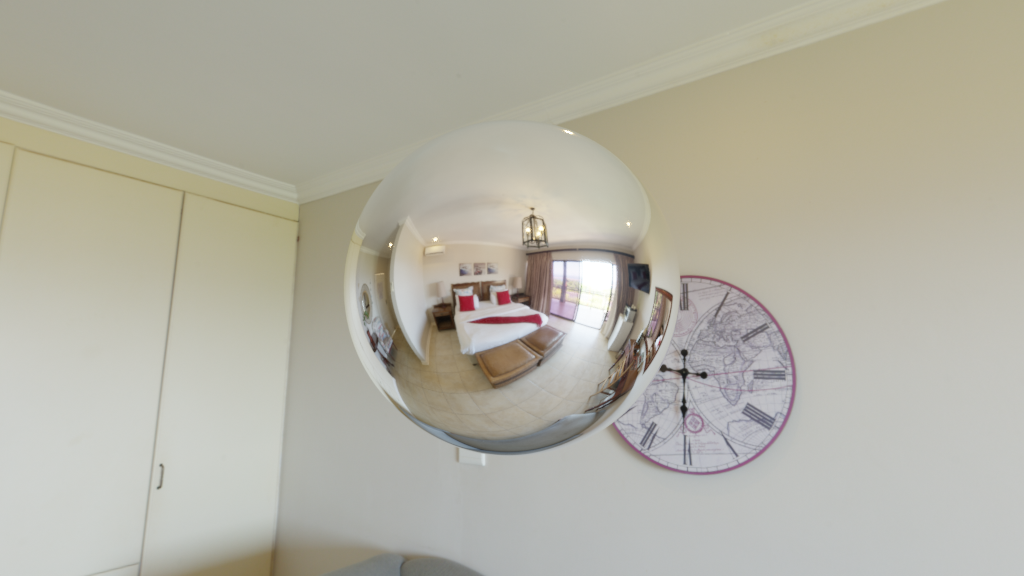}{seaview suite}\hspace{0.015\textwidth}%
  \hdritile{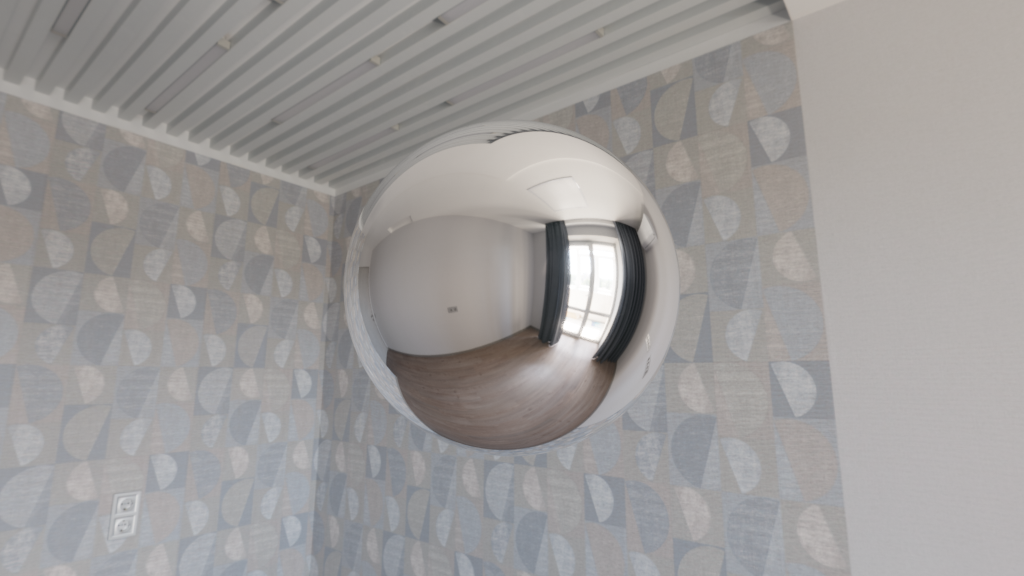}{small room 1}
  \par\vspace{3pt}
  \makebox[\textwidth][c]{%
    \hdritile{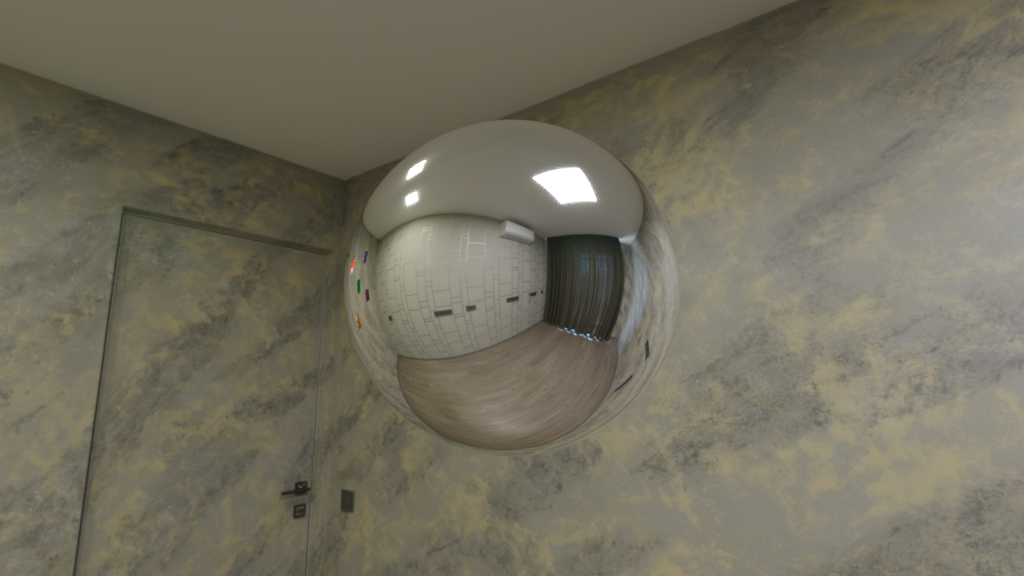}{small room 2}\hspace{0.015\textwidth}%
    \hdritile{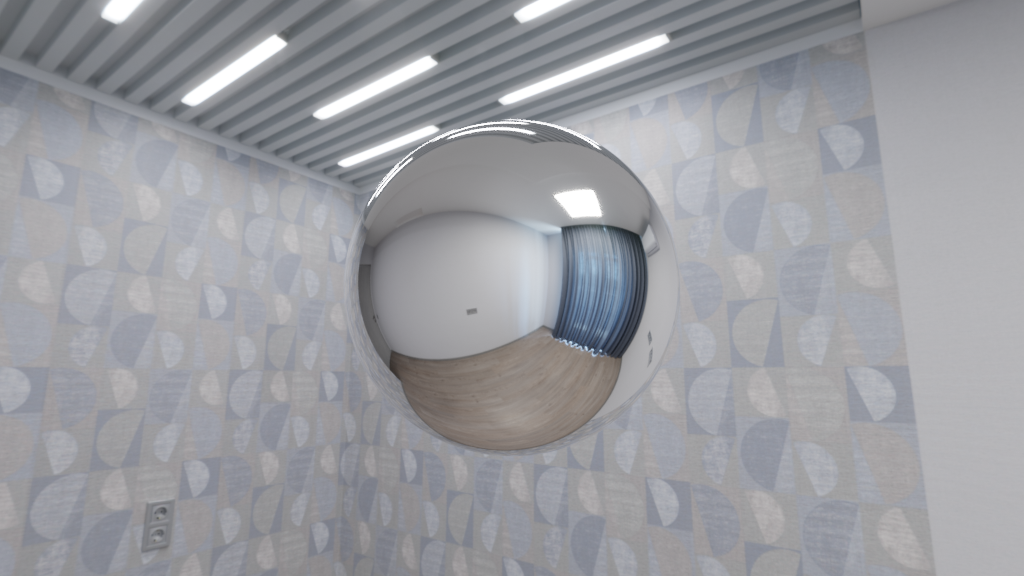}{small room 3}\hspace{0.015\textwidth}%
    \hdritile{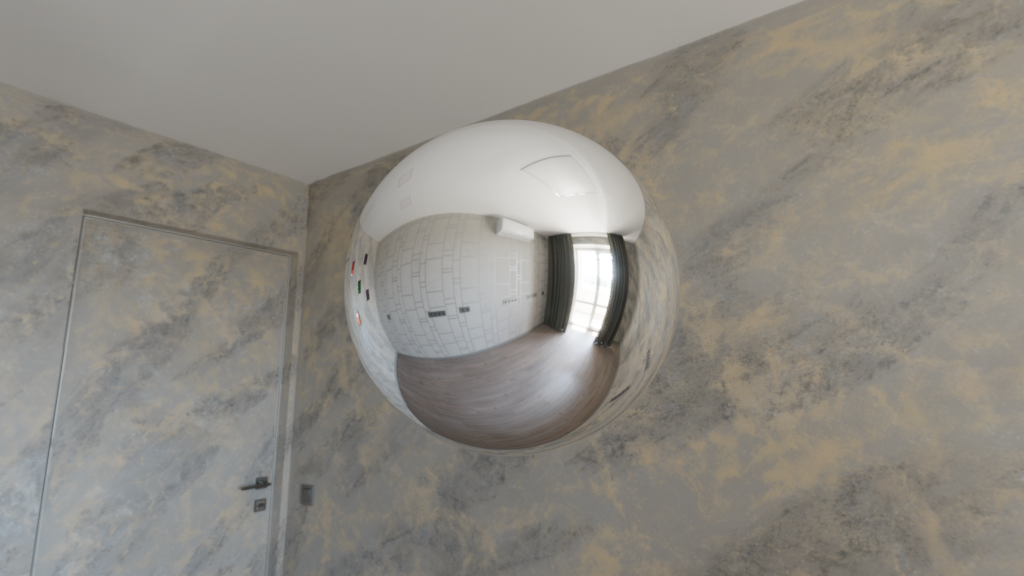}{small room 4}}
  \caption{
    \textbf{Environment maps.}
    The seven environment maps, each rendered as a standard HDRI probe: a chrome
    ball standing in the map used as the world background. One map is sampled per
    scene and serves as illumination and background for all $48$ frames.
  }
  \label{fig:scene-hdri}
\end{figure}

}

\FloatBarrier
\subsection{Physics-Grounded Oracle Rollout Generation}
\label{sec:oracle}

{
Each scenario is simulated with a material-appropriate solver, configured to
prioritize numerical stability and high-fidelity physical evolution over
real-time performance.
Rigid bodies use a MuJoCo-based solver~\citep{todorov2012mujoco}, ropes use
vertex block descent (VBD)~\citep{chen2024vbd}, cloth uses the Style3D solver
in Newton~\citep{newton2025}, deformable volumes and liquids use implicit
material point methods (MPM)~\citep{stomakhin2013mpm}, and gases use the
Mantaflow grid solver~\citep{mantaflow2020}.
The resulting native representations---surface meshes for solids, particles
for liquids, and volumetric fields for gases---are converted into standardized
visual observations through material-specific rendering: meshes are
path-traced directly, liquid particles are reconstructed with
SplashSurf~\citep{loschner2023splashsurf} for reflection and refraction, and
gas fields are rendered as participating media.
All rollouts are rendered in Blender~\citep{blender2024} at $1920\times1080$,
$24$~fps, and $48$ frames, using a fixed $4$K equirectangular HDR environment
map per sequence.
In addition to RGB frames, we provide structured auxiliary channels for
reference-based and physics-grounded evaluation: solid and liquid scenes
include camera-space normals, metric depth, and object-identity masks, while
gas scenes provide continuous opacity channels encoding smoke visibility and
foreground occlusion.
The simulation defines the reference dynamics, while rendering produces their
visual observations and evaluation signals.

\paragraph{Reference Simulation Configurations}
Table~\ref{tab:benchmark-solvers} lists the material-specific backends and
numerical settings. These configurations prioritize stable reference rollouts
rather than real-time throughput. Rigid-body simulation additionally uses full
inertia tensors and explicit penetration correction.
\begin{table}[t]
\centering
\small
\setlength{\tabcolsep}{4pt}
\renewcommand{\arraystretch}{1.15}
\caption{\textbf{Reference solver configurations.} Rates are simulation rates,
not video frame rates. Iteration counts retain the source's per-step convention;
substeps are listed separately.}
\label{tab:benchmark-solvers}
\begin{tabularx}{\linewidth}{@{}
    >{\raggedright\arraybackslash}p{0.16\linewidth}
    >{\raggedright\arraybackslash}p{0.35\linewidth}
    >{\raggedright\arraybackslash}X@{}}
\toprule
System & Backend & Configuration \\
\midrule
Rigid bodies
& Newton's MuJoCo-based solver~\citep{todorov2012mujoco}
& $240$~Hz; $200$ solver iterations; up to $50$ CCD iterations per step \\
Ropes
& Newton's vertex block descent (VBD)~\citep{chen2024vbd}
& $32$ substeps; $25$ iterations per step \\
Cloth
& Style3D cloth solver in Newton~\citep{newton2025}
& $25$ substeps; $10$ Newton and $20$ linear iterations per step \\
Soft volumes
& Newton's implicit material point method (MPM)~\citep{stomakhin2013mpm},
with affine particle-in-cell (APIC) transfer~\citep{jiang2015apic}
& $240$~Hz; $200$ iterations per step \\
Liquids
& Implicit MPM
& $120$~Hz; particle counts reaching millions per scene \\
Gases
& Mantaflow grid solver~\citep{mantaflow2020}
& Up to $2.3$ million cells \\
\bottomrule
\end{tabularx}
\end{table}

\paragraph{Material-specific rendering}
Rigid and soft bodies are represented as surface meshes, liquids as particles,
and gases as volumetric fields. Solid meshes are path-traced directly. Liquid
particles are reconstructed into surfaces using
SplashSurf~\citep{loschner2023splashsurf} for reflection and refraction. Gas fields
are rendered as participating media, integrating scattering and absorption
along camera rays. This rendering stage converts the solver outputs into visual
observations without defining the simulated dynamics.

\paragraph{Rendering settings}
Blender~\citep{blender2024} produces $48$ frames at $1920\times1080$ and
$24$~fps per source rollout, with denoising and up to $96$ samples per pixel.
A fixed $4$K equirectangular high-dynamic-range environment map supplies both
lighting and background within each sequence; visual attributes may vary
across sequences.

\paragraph{Auxiliary channels}
Each scene includes numbered RGB frames and an object-identity manifest.
For solid and liquid scenes, we export camera-space normals and metric depth
in $16$-bit OpenEXR, together with object-identity masks. Liquid masks separate
the reconstructed surface from surrounding solids, including glass containers.
For gases, continuous opacity channels replace binary masks: the first channel
records smoke opacity, while object channels are attenuated by foreground smoke
transmittance. These channels describe visible support and occlusion; they do
not constitute a recovered three-dimensional density field.

}

\subsection{Physics-Preserving Photorealistic Translation}
\label{sec:translation}

\begin{figure}[t]
    \centering
    \includegraphics[width=\linewidth]{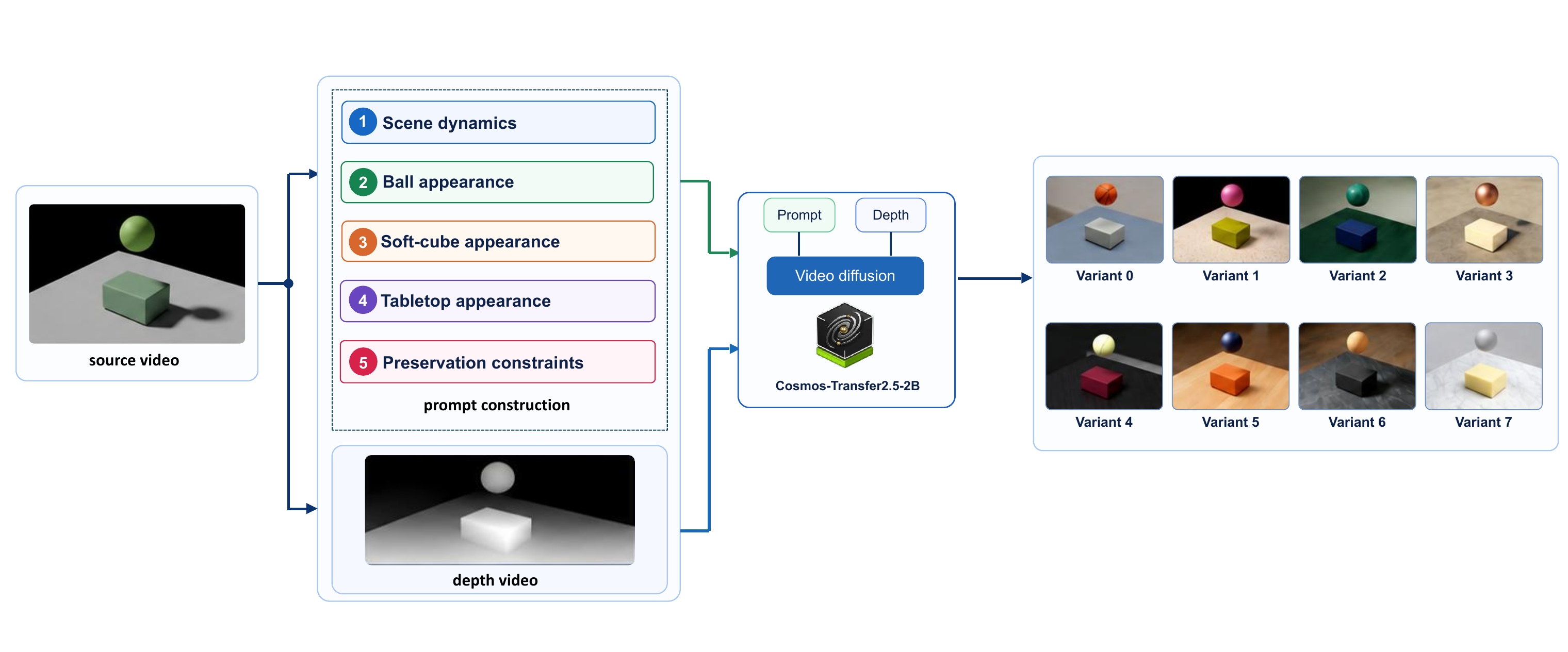}
    \caption{\textbf{Photorealistic translation pipeline}.
    \emph{Left}: source simulation video.
    \emph{Middle}: metadata-derived appearance prompt specifying materials and
    structure-preservation constraints.
    \emph{Right}: the transferred video, intended
    to vary appearance while retaining source geometry and motion.}
    \label{fig:translation}
    \label{fig:placeholder}
\end{figure}

Synthetic appearance can introduce a visual-domain bias into physical evaluation.
Following \citet{hui2026seeingrealismsimulationefficient}, we use
Cosmos-Transfer2.5-2B~\citep{nvidia2025cosmostransfer25} to generate appearance
variants conditioned on the source RGB, estimated depth, and material prompts.
Depth conditioning and explicit prompt constraints aim to retain scene geometry,
viewpoint, and motion while varying visual materials. This broadens the appearance
distribution available for evaluation and fine-tuning without redefining the
simulation-derived physical target. Each source rollout used in translation
receives eight variants. 
Figure~\ref{fig:translation} illustrates the appearance-translation
pipeline, from source simulation videos and metadata-derived prompts
to appearance-transferred outputs.
\paragraph{Conditioning}
Following \citet{hui2026seeingrealismsimulationefficient}, we apply
Cosmos-Transfer2.5-2B~\citep{nvidia2025cosmostransfer25} to source
simulation videos using depth control and appearance prompts.
Depth sequences are estimated from source RGB using the ViT-S variant
of Video Depth Anything~\citep{video_depth_anything}, rather than
taken from simulator-exported depth. Simulator metadata is used separately
to construct the prompts. The standard pipeline uses no edited first-frame
or additional image condition. 

For the draping-flag scenario, directly specifying and modifying patterns
on the flag fabric in the simulator is cumbersome. We therefore use
appearance transfer to introduce flag patterns: FLUX.2-klein-4B \citep{flux-2-2025} edits
the flag appearance in the first frame, which is then provided as an
additional image condition to Cosmos-Transfer2.5-2B. Depth is estimated
from the original simulation video to guide the cloth geometry and motion.
Standard inference uses 36 sampling steps, guidance 3, and depth-control
weight 1.0. Outputs contain 48 frames at 24~fps with a resolution of
$1280\times704$.

\paragraph{Appearance prompts}
For each source video, we construct appearance prompts from scene metadata,
combining a photorealistic rendering instruction, scenario-specific dynamics,
and appearance specifications for the relevant objects and support surfaces.
Where applicable, opaque objects are assigned varied materials, while
transparent objects are instructed to preserve their glass appearance.
Fluid prompts additionally constrain liquid appearance and vessel geometry.
Prompts request preservation of object count, geometry, layout, viewpoint,
and motion. Appearance choices are generated deterministically from source
and variant identifiers under a recorded prompt policy; prompts and generation
seeds are saved for reproducibility. These conditions encourage structural
and temporal preservation but do not guarantee it.

\paragraph{Translated-set size}
We translate 800 of the 960 source videos: all 128 videos from each of
the three rigid-body and three soft-body scenarios, together with 32
videos from the draining-tank scenario. For the draping-flag scenario, quality checks on the edited first frames leave 896 translated videos across its 128 source videos. 
Generating eight appearance
variants per source video yields 6,272 translated videos in total.

{\paragraph{Quantitative fidelity evaluation}
We evaluate $120$ translated--simulation video pairs across all twelve
scenario families, with ten pairs per family. The analysis includes both
the seven scenarios selected for the translated subset and five additional
scenarios tested to assess the applicability of transfer. Mixed-material
components are evaluated separately, yielding $160$ material-specific
evaluations. We compare frames $1$--$47$ using fixed spatial mapping and
nominal timestamp alignment, without per-frame registration or temporal
warping. Results are averaged equally over source instances.

\begin{table*}[t]
\centering
\scriptsize
\setlength{\tabcolsep}{4pt}
\renewcommand{\arraystretch}{1.15}
\caption{Reference consistency of appearance-transferred videos.
Each scenario contains ten video pairs; repeated scenario rows evaluate
different material components of the same pairs.
$H$ denotes the reference image height.
Dashes indicate metrics not reported for that component.
Smoke IoU measures the opacity-thresholded support domain.
Scores include automatic segmentation and tracking errors.}
\label{tab:transfer-fidelity}
\begin{tabular}{@{}lllrrrr@{}}
\toprule
Group & Scenario & Component & Pairs &
IoU $\uparrow$ & Centroid / $H$ $\downarrow$ &
Temporal FSS ($0.10H$) $\uparrow$ \\
\midrule
Selected & Falling objects & Rigid & 10 & 0.8561 & 0.0072 & --- \\
Selected & Rolling objects & Rigid & 10 & 0.9165 & 0.0022 & --- \\
Selected & Dominoes & Rigid & 10 & 0.9068 & 0.0031 & --- \\
Selected & Falling objects on soft pad & Rigid & 10 & 0.8301 & 0.0050 & --- \\
Selected & Falling objects on soft pad & Soft pad & 10 & 0.9549 & 0.0018 & --- \\
Selected & Gravity draping flag & Cloth & 10 & 0.9336 & 0.0039 & --- \\
Selected & Gravity tightening soft rope & Rigid load & 10 & 0.8733 & 0.0037 & --- \\
Selected & Gravity tightening soft rope & Soft rope & 10 & 0.6885 & 0.0139 & --- \\
Selected & Draining tank & Liquid & 10 & 0.9437 & --- & 0.7402 \\
\midrule
Additional tested & Rigid objects in water tank & Rigid & 10 & 0.4794 & 0.0306 & --- \\
Additional tested & Rigid objects in water tank & Liquid & 10 & 0.8865 & --- & 0.2976 \\
Additional tested & U-connector & Liquid & 10 & 0.9498 & --- & 0.6527 \\
Additional tested & Gas flame heating & Smoke & 10 & 0.7331 & --- & 0.2967 \\
Additional tested & Gas smoke stack & Smoke & 10 & 0.7045 & --- & 0.4332 \\
Additional tested & Impact smoke dispersion & Rigid & 10 & 0.4194 & 0.0269 & --- \\
Additional tested & Impact smoke dispersion & Smoke & 10 & 0.7717 & --- & 0.3984 \\
\bottomrule
\end{tabular}
\end{table*}

Table~\ref{tab:transfer-fidelity} supports selective application rather
than uniform fidelity assumptions. Selected rigid components achieve
IoUs of $0.8301$--$0.9165$ and centroid distances of
$0.0022$--$0.0072H$; soft-pad and cloth IoUs are $0.9549$ and $0.9336$.
Thin-rope IoU is lower ($0.6885$), while its boundary Chamfer distance is
$0.0040H$, illustrating the need for complementary measurements.
The additionally tested water-tank and smoke-impact rigid components
have lower IoUs of $0.4794$ and $0.4194$. Spatial overlap alone can also
mask temporal discrepancies: water-tank liquid achieves IoU $0.8865$ but
temporal-change FSS $0.2976$, compared with $0.7402$ for draining tank.
Smoke temporal-change FSS ranges from $0.2967$ to $0.4332$.
Despite high U-connector IoU ($0.9498$), visual inspection identifies
apparent leakage through the pipe bottom, motivating its exclusion.
These observations support combining spatial and temporal measurements
with visual quality control. Since the measurements also include
segmentation, tracking, and alignment errors, they do not isolate
transfer-induced physical changes or guarantee exact preservation.}

\subsection{Benchmark Statistics and Quality Control}
\label{sec:statistics}

The benchmark comprises $960$ source scenes across twelve scenario families,
with $128$ scenes per rigid- or soft-body scenario and $32$ scenes per liquid
or gas scenario (Table~\ref{tab:scenarios}).
Each rollout contains $48$ frames at $1920\times1080$ and $24$~fps, spanning $2$~s. 
The appearance-translated set contains $6{,}272$ videos. 
Quality control combines \emph{pre-compilation validation} of initial configurations with \emph{manual inspection} of complete rollouts. 
Invalid states, interpenetration, inadequate visibility, incorrect
physical evolution, and uninformative randomizations are rejected. 
Scene-level seed ranges isolate resampling from other instances.

\paragraph{Pre-compilation validation}
Initial configurations are checked for interpenetration, out-of-range physical
or visual parameters, scenario-specific constraint violations, and inadequate
camera framing. Rejected samples are redrawn from scene-specific seed ranges,
so rejection in one instance does not alter other scenes' randomization.

\paragraph{Manual rollout inspection}
Complete sequences are reviewed for interpenetration, incomplete visibility,
incorrect physical evolution, and degenerate initial randomizations that fail
to expose the intended behaviour. These checks screen for invalid or
uninformative references; they are not presented as a quantitative convergence
or simulator-accuracy study.

%% file: metric.tex
\section{Reference-Based Physical Evaluation}
\label{sec:eval}

We measure fidelity to the observable evolution of a specified simulation reference, rather than the physical plausibility of alternative futures. Because physical errors manifest differently across materials, our framework combines material-specific geometric observables with their temporal evolution. This separates the aspects of reference disagreement that a single appearance-based metric may conflate.

\subsection{Evaluation Formulation}
\label{sec:eval-formulation}

Each sample pairs a reference rollout with a generated continuation conditioned on the same initial image. Let $G_t, P_t \subseteq \Omega$ denote their visible regions at reference frame $t$. We compare them using a fixed spatial mapping and the declared frame rates, without per-frame registration or temporal warping, preserving position and timing errors. Reference regions come from benchmark annotations; predicted regions are supplied as masks or extracted using SAM~2~\cite{ravi2025sam2}.

For physical evaluation of generated videos, whole-frame similarity mixes appearance variation with physical disagreement: lighting may change without changing motion, while a localized motion error may affect few pixels~\cite{jain2026rigidbench,motamed2025physicsiq}. We therefore compare visible geometry and its evolution, retaining SSIM and RGB-frame-difference discrepancies as baselines.

\paragraph{Observation and alignment conventions}
Let $\Omega$ have height $H$ and width $W$. A single spatial mapping and the declared frame rates place predictions on the reference clock; no per-frame registration or time warping is fitted. Rollout-level mask measurements exclude the conditioning frame, and image-space distances are normalized by $H$. Reference masks come from scene annotations, with opacity thresholding for smoke. SAM~2~\cite{ravi2025sam2}, when used, is initialized with the reference frame-0 region. Segmentation and tracking introduce observation errors, so conditional measurements are interpreted together with the observations on which they are defined and their coverage.

\paragraph{Alignment and averaging}
The default mapping uses uniform scaling with relative aspect-ratio tolerance $10^{-3}$. Masks and visibility use nearest-frame sampling on the reference clock; point coordinates use linear interpolation. Mask summaries exclude frame~0 and stop at the shared endpoint. Rigid mask metrics average finite actors within each frame, then frames; soft and fluid metrics average finite frames per actor, then actors. Point errors pool jointly visible point--frame pairs.

\paragraph{Empty observations}
One empty mask gives zero overlap/F1/FSS and soft/fluid distance penalty $\sqrt{H^2+W^2}/H$; rigid distances require both masks. Both-empty masks are excluded from spatial comparisons, except rigid IoU equals one. Temporal FSS is excluded when neither support changes and is zero when exactly one changes. Undefined entries are excluded from finite means, with coverage reported.

\subsection{Material-Specific Observables}
\label{sec:eval-observables}

\subsubsection{Rigid bodies.}
Following object-centric evaluation~\cite{jain2026rigidbench,li2025pisa}, we combine IoU, centroid distance, and foreground Chamfer distance. The distance terms remain informative when masks are disjoint or their centroids coincide despite different shapes. Surface-point trajectories additionally capture motion, including rotation, that silhouettes may miss.

For nonempty regions, overlap and centroid displacement are
\begin{align}
  J_t &= \frac{|P_t \cap G_t|}{|P_t \cup G_t|}, \label{eq:iou}\\
  D_{\mathrm{ctr}}(t) &= \frac{\lVert \mathbf{c}(P_t) - \mathbf{c}(G_t) \rVert_2}{H}, \label{eq:ctr}
\end{align}
where $\mathbf{c}(M)$ is the region centroid. Foreground Chamfer distance $D_{\mathrm{CD}}^{\mathrm{fg}}$ compares foreground-pixel distributions, including shape differences that leave the centroid unchanged. These measurements describe visible geometry, not its unique physical cause; orientation and occlusion also affect the masks.

\paragraph{Surface-point motion}
Indexed meshes retain surface correspondences across frames. We project these points through the reference trajectory and compare them with tracks from the generated video, capturing motion that region overlap alone may miss.

\paragraph{Point motion}
Up to 20 queries per actor are sampled from the initial mask with seed~42 and three-pixel erosion, falling back to the original mask when necessary. Reference mesh points retain fixed barycentric coordinates and are projected through the rendering camera; available depth and object poses provide an alternative reference construction. CoTracker3~\cite{karaev2025cotracker3} tracks the same queries in the prediction. $D_{\mathrm{ATE}}$ is mean Euclidean point error divided by $H$ over jointly visible pairs; reference visibility checks projection, actor membership, and occlusion.

\subsubsection{Soft bodies.}
Correct placement does not imply correct deformation. We combine overlap and boundary agreement with initially normalized width, height, and area curves to characterize the magnitude and timing of projected deformation. Presence and component-count measurements describe visible-region consistency.

Boundary Chamfer $D_{\mathrm{CD}}^{\partial}$ measures typical contour displacement; symmetric 95th-percentile distance $D_{95}^{\partial}$ captures larger deviations without using the single worst pixel~\cite{taha2015metrics}. Boundary F1 complements these distances.

For deformation response, bounding-box height, width, and mask area are each normalized by their own initial value in the reference or prediction. Their mean absolute discrepancy defines response error $E$. Because normalization can conceal constant scale differences, $E$ is interpreted with absolute overlap. These projected measurements depend on pose and occlusion and do not estimate material strain. Presence and component-count errors characterize visible-region consistency, not material topology.

\subsubsection{Liquids.}
IoU measures global support, Boundary IoU~\cite{cheng2021boundaryiou} emphasizes fronts, and the Fractions Skill Score (FSS)~\cite{roberts2008fss} compares occupancy at multiple spatial scales. To distinguish spatial overlap from actual evolution, we also apply FSS to support changes between successive distinct predicted observations. This temporal FSS penalizes frozen support when the reference changes, while remaining insensitive to motion within unchanged support.

Boundary IoU $B_\tau$~\cite{cheng2021boundaryiou} emphasizes front alignment. For scale-aware occupancy comparison, FSS~\cite{roberts2008fss} is
\begin{equation}
  \mathrm{FSS}_s(P,G) = 1 - \frac{\sum_x \left[f_s(P,x) - f_s(G,x)\right]^2}{\sum_x \left[f_s(P,x)^2 + f_s(G,x)^2\right]}, \label{eq:fss}
\end{equation}
where $f_s(M,x)$ is the foreground fraction in a square window of width approximately $sH$ centered at $x$. We use $s \in \{0.02, 0.10\}$; larger windows tolerate more local displacement but resolve less detail.

Let $a(t)$ denote the preceding distinct predicted observation on the reference clock. Temporal FSS applies Equation~\eqref{eq:fss} to changed support:
\begin{equation}
  \Delta\mathrm{FSS}_s(t) = \mathrm{FSS}_s\!\left(P_t \triangle P_{a(t)},\, G_t \triangle G_{a(t)}\right), \label{eq:dfss}
\end{equation}
where $\triangle$ denotes symmetric difference. A frozen prediction yields zero whenever reference support changes over the interval. This comparison discards the direction of support change and motion within unchanged support.

\subsubsection{Smoke.}
We threshold reference opacity and compare the resulting visible support with RGB-derived predicted regions. Coarse occupancy and temporal FSS assess support distribution and change; spread and onset diagnostics characterize plume expansion. These measurements do not recover opacity amplitude or physical density. Detailed definitions are given below.

Reference support is derived from rendered two-dimensional opacity:
\begin{equation}
  G_t = \{x : \alpha_t(x) > \theta\}. \label{eq:smokesupport}
\end{equation}
The default is $\theta = 0.25$, with $0.10$ and $0.50$ as sensitivity settings. Coarse occupancy and temporal FSS compare visible support; spread and expansion-onset diagnostics describe its extent and timing. Narrow boundary bands and fine temporal windows are retained as sensitivity diagnostics. Since predictions provide binary support, these measurements estimate neither opacity amplitude nor physical density.

\paragraph{Smoke and appearance}
Smoke spread is $r(M)=\sqrt{|M|^{-1}\sum_{x\in M}\lVert x-\mathbf{c}(M)\rVert_2^2}\,/H$; onset is the first crossing of $1.1$ times each side's rollout-start spread. We report spread-curve MAE and absolute onset-time error; absent or zero starting spread makes onset undefined, and unmatched crossings are missing or extra events. Declared occluders above opacity $0.5$ are excluded on both sides. Temporal changes are compared only where both interval endpoints are observable.

\subsubsection{Shared geometry and presence settings}

\paragraph{Geometry and spatial scales}
Contours use $3\times 3$ square erosion with zero exterior padding. Boundary Chamfer averages the two directed mean distances; HD95 takes the larger directed 95th percentile. Rigid foreground Chamfer sums the directed means over all foreground pixels. All distances divide by $H$. Boundary F1 uses an elliptical matching radius $\max(1,\mathrm{round}(0.01H))$. Boundary IoU uses inner bands from $\max(1,\mathrm{round}(\tau H))$ erosion iterations, $\tau \in \{0.005, 0.01\}$. FSS windows are $sH$, $s \in \{0.02, 0.10\}$, rounded to positive integers and increased by one if even, with zero exterior occupancy and fixed window area.

\paragraph{Presence and temporal support}
Fluid presence requires $\max(4,\mathrm{round}(10^{-4}HW))$ foreground pixels; missing and false-positive rates divide by reference-present and reference-absent frame counts. Components use eight-connectivity, discarding areas below $\max(4,\mathrm{round}(10^{-3}A))$, with $A$ the initial reference area for soft bodies and maximum reference area for fluids. For temporal FSS, the prediction index is $j(t)=\mathrm{round}(t f_P/f_G)$. Evaluate transitions only when this index changes, using the previous such observation (initially frame~0) as $a(t)$ in Equation~\eqref{eq:dfss}.

\subsection{Unified Physical Consistency Score}
\label{sec:eval-score}

Defined scores lie in $[0,100]$, with higher values indicating closer reference agreement; this shared range does not calibrate errors across materials. Components and observation coverage accompany each aggregate. The rigid-body score weights overlap, foreground geometry, centroid agreement and point motion equally. For soft bodies, $G$ measures geometry, $D$ displacement and deformation response, and $I$ visible-instance consistency. For liquids, $S$ combines spatial metrics and $T$ summarizes temporal FSS:
\begin{align}
  S_{\mathrm{soft}} &= 100\, G^{0.50} D^{0.35} I^{0.15}, \label{eq:soft}\\
  S_{\mathrm{liquid}} &= 100\sqrt{S\,T}. \label{eq:liquid}
\end{align}
The geometric means prevent complete failure in one factor from being compensated by another. Weights and error scales remain design choices requiring empirical assessment. The smoke score combines IoU with coarse-scale occupancy and temporal FSS. Aggregation details appear below.

Distance and response errors are mapped to bounded agreement values before aggregation. The rigid-body score equally weights overlap, foreground geometry, centroid agreement, and surface-point motion, incorporating mask and track coverage. It requires both reference correspondences and predicted tracks.

For Equation~\eqref{eq:soft}, $G$ combines IoU and boundary F1; $D$ combines centroid and relative-response agreement; and $I$ measures visible presence and component-count agreement. The exponents and error scales are design choices requiring empirical assessment; $I$ does not measure material topology.

For Equation~\eqref{eq:liquid}, $S$ averages IoU, Boundary IoU, and occupancy FSS after averaging scales within each family. $T$ averages temporal FSS over its two scales. A zero temporal term forces a zero aggregate. The liquid score applies to references with visible, changing support and predictions covering the reference duration. Equation~\eqref{eq:smoke} defines the smoke score.

The material scores combine complementary measurements of placement, deformation, and support evolution. Let $\phi(e;b)=2^{-e/b}$ and $\psi(e;b)=e^{-e/b}$ for height-normalized errors; bars denote rollout averages. The rigid score is
\begin{equation}
  S_{\mathrm{rigid}} = 25\Big[\bar J + c_m\,\phi(\bar D_{\mathrm{CD}}^{\mathrm{fg}};0.20) + c_m\,\phi(\bar D_{\mathrm{ctr}};0.10) + c_p\,\phi(\bar D_{\mathrm{ATE}};0.10)\Big], \label{eq:rigid}
\end{equation}
where $c_m$ is joint mask visibility divided by union visibility over actor--frame pairs, and $c_p$ is jointly visible point--frame pairs divided by reference-visible pairs. Zero coverage makes the corresponding term zero; other unavailable required terms invalidate the score.

For the soft-body score in Equation~\eqref{eq:soft},
\begin{equation}
  \begin{aligned}
    G &= \tfrac{1}{2}\big(\bar J + \bar F^{\partial}\big), \qquad
    D = \sqrt{\psi(\bar D_{\mathrm{ctr}};0.10)\,\psi(E;0.25)},\\
    I &= \sqrt{\big[1-\mathrm{clip}_{[0,1]}(r_{\mathrm{miss}}+r_{\mathrm{fp}})\big]\big(1-r_{\mathrm{comp}}\big)},
  \end{aligned} \label{eq:softGDI}
\end{equation}
where $E$ averages the three relative-curve errors, $r_{\mathrm{miss}}$ and $r_{\mathrm{fp}}$ are missing and spurious-presence rates over all rollout frames, and $r_{\mathrm{comp}}$ is component-count mismatch conditional on both masks being visible. Complete presence mismatch gives $I=0$ even without component support; other non-finite required terms invalidate the score.

For the liquid score in Equation~\eqref{eq:liquid},
\begin{equation}
  \begin{aligned}
    S &= \tfrac{1}{3}\Big[\bar J + \tfrac{1}{2}\sum_{\tau\in\{0.005,0.01\}} \bar B_\tau + \tfrac{1}{2}\sum_{s\in\{0.02,0.10\}} \mathrm{FSS}_s\Big],\\
    T &= \tfrac{1}{2}\sum_{s\in\{0.02,0.10\}} \Delta\mathrm{FSS}_s.
  \end{aligned} \label{eq:liquidST}
\end{equation}
The score requires visible, changing reference support and full reference-duration coverage. Soft and liquid sample scores average object totals only when all objects are valid.

For smoke at $\theta=0.25$,
\begin{equation}
  S_{\mathrm{smoke}} = 100\sqrt{\tfrac{1}{2}\big(\bar J + \mathrm{FSS}_{0.10}\big)\,\Delta\mathrm{FSS}_{0.10}}. \label{eq:smoke}
\end{equation}
Full reference coverage, visible reference support, an observable reference change, and finite component means are required.

\subsection{Appearance and Temporal Baselines}
\label{sec:eval-baselines}

SSIM measures frame-level appearance agreement. The temporal baseline measures the discrepancy between consecutive RGB-frame differences in the reference and prediction. Neither isolates material-specific geometry or support.

SSIM uses an $11\times 11$ Gaussian window with $\sigma=1.5$ and standard $C_1=0.01^2$, $C_2=0.03^2$ on RGB in $[0,1]$. The RGB temporal baseline is the negative mean squared difference between reference and predicted consecutive-frame RGB increments. RGB uses linear temporal interpolation for rigid scenes and nearest-frame sampling otherwise; rigid appearance includes frame~0.

\subsection{Validation against Human Judgment}
\label{sec:eval-human}

{We evaluate agreement with human reference-fidelity judgments using four
video models and $640$ pairwise comparisons over $320$ reference instances
across all four material categories.
The present analysis includes five ratings per comparison.
We retain comparisons where at least four of five annotators prefer the
same prediction, yielding $247/640$ consensus comparisons.
Composite scores agree with human consensus on $75.00\%$, $82.81\%$,
$79.59\%$, and $77.59\%$ of retained comparisons for rigid bodies, soft
bodies, liquids, and smoke, respectively, as shown in Table\ref{tab:human-response-counts}.
These results measure agreement on the consensus subset rather than
all comparisons. The annotation protocol, analysis selection, confidence intervals, inter-rater reliability,
and comparisons with individual geometric metrics are reported below. }

\subsubsection{Protocol}
{The study evaluates reference fidelity: which prediction better reproduces
the physical evolution shown in a shared simulation reference?
We evaluate Wan2.2-TI2V-5B, Cosmos-Predict2.5-2B, Cosmos3-Edge, and
HunyuanVideo-1.5 on $320$ references across twelve scenario families,
with $80$ references per material category.
Each reference appears in two distinct model-pair comparisons.
The resulting $640$ comparisons cover all six unordered combinations
of the four models.

This analysis uses pairwise preference judgments from ten annotators.
Five annotators assess the rigid/soft comparisons, and five assess
the liquid/gas comparisons, yielding $3{,}200$ judgments.
Each of the $640$ comparisons receives five ratings.

Model identities and metric preferences are hidden from annotators.
The left/right assignment is randomized in the task manifest;
annotators evaluating the same comparison receive the same recorded
display orientation.
Each item displays a shared reference and two predictions, with responses
\emph{left}, \emph{right}, \emph{tie}, and \emph{unable to judge}.

\paragraph{Consensus selection}
We report metric agreement only on comparisons where at least four
of five annotators prefer the same prediction.
Ties and unjudgeable responses remain in the five-rater denominator
but do not support either direction.
This retains $247/640$ comparisons.}

\subsubsection{Agreement with Human Consensus}

{ All metrics use the same saved model outputs and reference instances.
Agreement is the fraction of retained comparisons on which the metric
preference matches the directional human consensus.
The composite, IoU, Chamfer, and centroid metrics are evaluated
on the same retained comparisons within each material category.
Table \ref{tab:human-consensus-metrics} reports agreement with human consensus for each metric across the four material categories.
No metric weights or error scales are fitted to these human labels.
Gas measurements use the \texttt{t025} configuration.

\begin{table}[t]
\centering
\small
\setlength{\tabcolsep}{4pt}
\caption{Composite agreement with human reference-fidelity consensus.
Coverage reports retained comparisons out of all $160$ comparisons
per category. Intervals are $95\%$ bootstrap confidence intervals.}
\label{tab:human-response-counts}
\label{tab:human-align-solid}
\label{tab:human-align-rigid}
\label{tab:human-align-soft}
\label{tab:human-align-fluid}
\label{tab:human-align-gas}
\begin{tabular}{@{}lrrrr@{}}
\toprule
Material & Coverage & Matches / $n$ & Agreement (\%) & 95\% CI \\
\midrule
Rigid  & 76 / 160 & 57 / 76 & 75.00 & [63.51, 85.06] \\
Soft   & 64 / 160 & 53 / 64 & 82.81 & [72.31, 92.06] \\
Liquid & 49 / 160 & 39 / 49 & 79.59 & [68.57, 90.20] \\
Gas    & 58 / 160 & 45 / 58 & 77.59 & [65.31, 88.68] \\
\bottomrule
\end{tabular}
\end{table}

The equal-category macro-average is $78.75\%$
with a $95\%$ confidence interval of $[73.32\%,84.02\%]$.
Intervals use $10{,}000$ scenario-stratified reference-cluster
bootstrap replicates, resampling together comparisons that share
the same reference.
Observed consensus labels are held fixed.

\begin{table}[t]
\centering
\small
\setlength{\tabcolsep}{5pt}
\caption{Metric agreement (\%) on the same human-consensus comparisons.
Chamfer uses foreground distance for rigid bodies and boundary distance
for the other materials. Centroid uses centroid distance for rigid
and soft bodies and centroid-trajectory error for liquids and gas.}
\label{tab:human-consensus-metrics}
\begin{tabular}{@{}lrrrrr@{}}
\toprule
Material & $n$ & Composite & IoU & Chamfer & Centroid \\
\midrule
Rigid  & 76 & 75.00 & 64.47 & 73.68 & 69.74 \\
Soft   & 64 & 82.81 & 84.38 & 81.25 & 84.38 \\
Liquid & 49 & 79.59 & 65.31 & 65.31 & 59.18 \\
Gas    & 58 & 77.59 & 75.86 & 75.86 & 74.14 \\
\bottomrule
\end{tabular}
\end{table}

Paired bootstrap comparisons use the same reference-cluster resampling.
The composite--IoU agreement difference for rigid bodies is
$+10.53$ percentage points ($95\%$ CI: $[+2.53,+18.61]$);
the composite--centroid difference for liquids is
$+20.41$ points ($95\%$ CI: $[+3.70,+38.64]$).
The remaining composite--baseline intervals include or touch zero.
These are exploratory pointwise comparisons without
multiple-comparison correction.}

\subsubsection{Inter-rater Reliability}

We assess inter-rater reliability before consensus filtering.
Nominal Krippendorff's $\alpha$ uses the labels
\emph{left}, \emph{right}, and \emph{tie},
treating \emph{unable to judge} as missing.
Comparisons with fewer than two substantive ratings do not enter
the reliability calculation: $26$ liquid comparisons and
$34$ gas comparisons are excluded on this basis.
Reliability intervals use scenario-stratified reference-cluster
bootstrap resampling conditional on the retained annotators. Table \ref{tab:human-interrater} reports Krippendorff’s $\alpha$ and pairwise agreement by material category.

\begin{table}[t]
\centering
\small
\setlength{\tabcolsep}{5pt}
\caption{Inter-rater reliability before consensus filtering.
Pairwise agreement is calculated among substantive ratings.}
\label{tab:human-interrater}
\begin{tabular}{@{}lrrr@{}}
\toprule
Material & Krippendorff's $\alpha$ & 95\% CI
& Pairwise agreement (\%) \\
\midrule
Rigid  & 0.441 & [0.357, 0.520] & 69.02 \\
Soft   & 0.424 & [0.353, 0.491] & 66.12 \\
Liquid & 0.490 & [0.405, 0.564] & 66.74 \\
Gas    & 0.331 & [0.245, 0.412] & 59.09 \\
\bottomrule
\end{tabular}
\end{table}

\subsubsection{Interpretation}

The results quantify metric alignment with clear human
reference-fidelity preferences across four models and all material
categories.
The composite has higher observed agreement than IoU for rigid bodies,
liquids, and gas, and higher agreement than Chamfer in all four categories.
It does not uniformly outperform individual metrics:
IoU and centroid agreement are higher for soft bodies.

Consensus-based agreement describes the retained $38.59\%$ of comparisons,
rather than the entire evaluation set.
It should therefore be interpreted together with coverage and
pre-filter inter-rater reliability.
The results do not establish a common physical-error scale across
materials or validate every physically plausible alternative future.

\subsection{Controlled Validation and Limitations}
\label{sec:eval-controlled}

On two liquid references (1080p, 24~fps, frames 1--47), controlled perturbations show sensitivity to displacement, delay, and freezing (Table~\ref{tab:perturb}). Freezing retains spatial agreement near 0.7 but yields zero temporal agreement and total score, demonstrating the complementary role of the temporal factor.

\begin{table}
  \centering
  \caption{Liquid score under controlled reference-mask perturbations.}
  \label{tab:perturb}
  \begin{tabular}{lcc}
    \toprule
    Perturbation & Draining tank & U-connector \\
    \midrule
    Identity                    & 100.0 & 100.0 \\
    Horizontal shift by $0.05H$ & 45.9  & 39.9  \\
    Delay by 1 frame            & 81.9  & 86.1  \\
    Delay by 4 frames           & 73.3  & 73.9  \\
    Frozen at frame 0           & 0.0   & 0.0   \\
    \bottomrule
  \end{tabular}
\end{table}

\paragraph{Limitations}
These image-space measurements depend on segmentation, tracking visibility, and temporal sampling. Earlier proxy-based development comparisons did not establish ranking superiority over simple baselines; the controls here demonstrate responses to prescribed perturbations.

%% file: results.tex
\section{Benchmarking Video Generation and World Models}
\label{sec:results}

\subsection{Experimental Setup}
\paragraph{Models}\begingroup\sloppy
We evaluate seven open-weight video generators---Wan2.2-TI2V-5B,
Cosmos-Predict2.5-2B, Cosmos3-Edge, HunyuanVideo-1.5,
CogVideoX1.5-5B-I2V, Wan2.1-I2V-14B, and Wan2.2-I2V-A14B---on the same
benchmark instances with identical initial images and prompts.
Each model uses its official inference implementation without benchmark-specific
fine-tuning, retaining its native resolution, frame rate, sampling steps, and
guidance scale.

\paragraph{Inference Configurations and Qualitative Comparisons}
We detail the inference configurations of the seven evaluated models, including
resolution, frame rate, sampling steps, and guidance scale. Each model uses its
official implementation and native settings without benchmark-specific
fine-tuning in Table~\ref{tab:models}. 
We also present representative frames for qualitative comparison
on one scene per material category---rigid bodies, soft bodies, liquids, and
gases---under identical initial-image and prompt conditions. These examples
illustrate differences in predicted dynamics and complement the quantitative evaluation in Figure~\ref{fig:qualitative}.

\paragraph{Evaluation data and coverage}
We select the evaluation appearance on a per-scenario basis. For scenario families with retained appearance-transferred videos, we use initial frames from those videos to condition generation; for families without retained transferred videos, we use initial frames from the raw simulation rollouts. Accordingly, appearance-transferred inputs are used for the three rigid-body scenarios, the three soft-body scenarios, and draining tank. Raw simulation inputs are used for rigid objects in water tank, U connector, and the three gas scenarios. All models are evaluated using the same selected inputs.

\begin{figure}[!t]
  \centering
  \begin{subfigure}[t]{0.49\linewidth}\centering
    \includegraphics[width=0.98\linewidth]{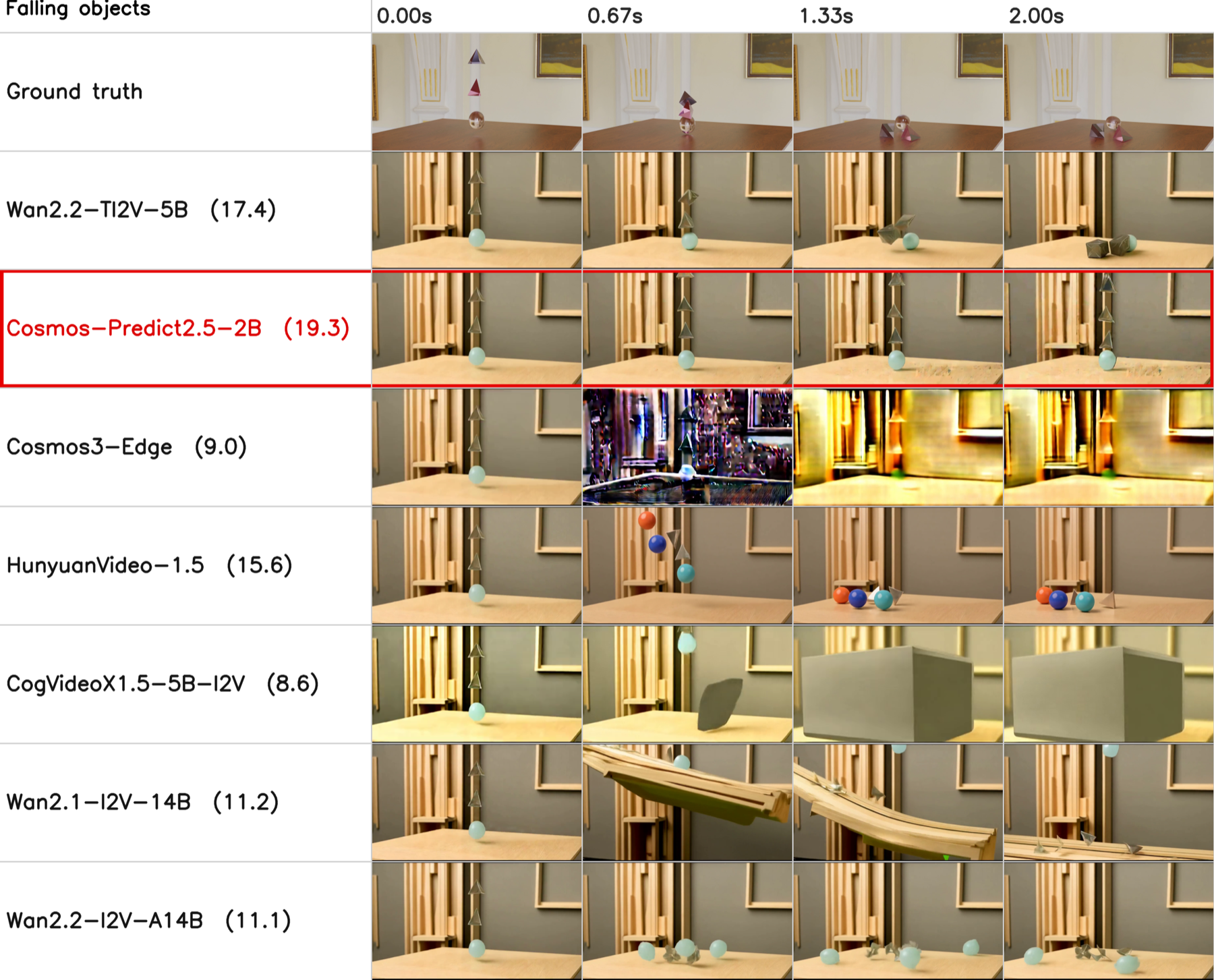}
    \caption{Rigid: falling objects.}\label{fig:qual-rigid}
  \end{subfigure}\hfill
  \begin{subfigure}[t]{0.49\linewidth}\centering
    \includegraphics[width=0.98\linewidth]{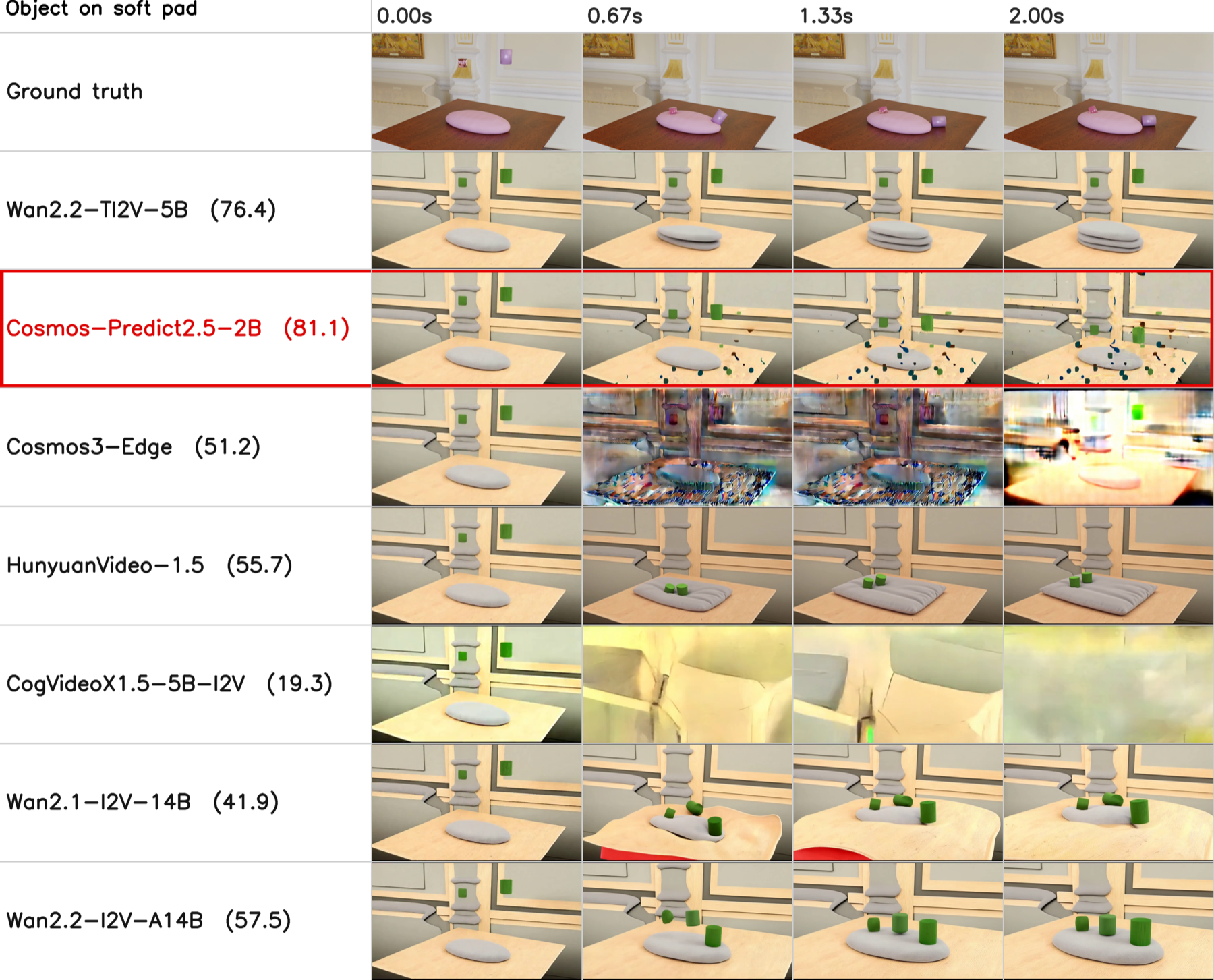}
    \caption{Soft: object falling on a soft pad.}\label{fig:qual-soft}
  \end{subfigure}

  \vspace{1.5mm}
  \begin{subfigure}[t]{0.49\linewidth}\centering
    \includegraphics[width=0.98\linewidth]{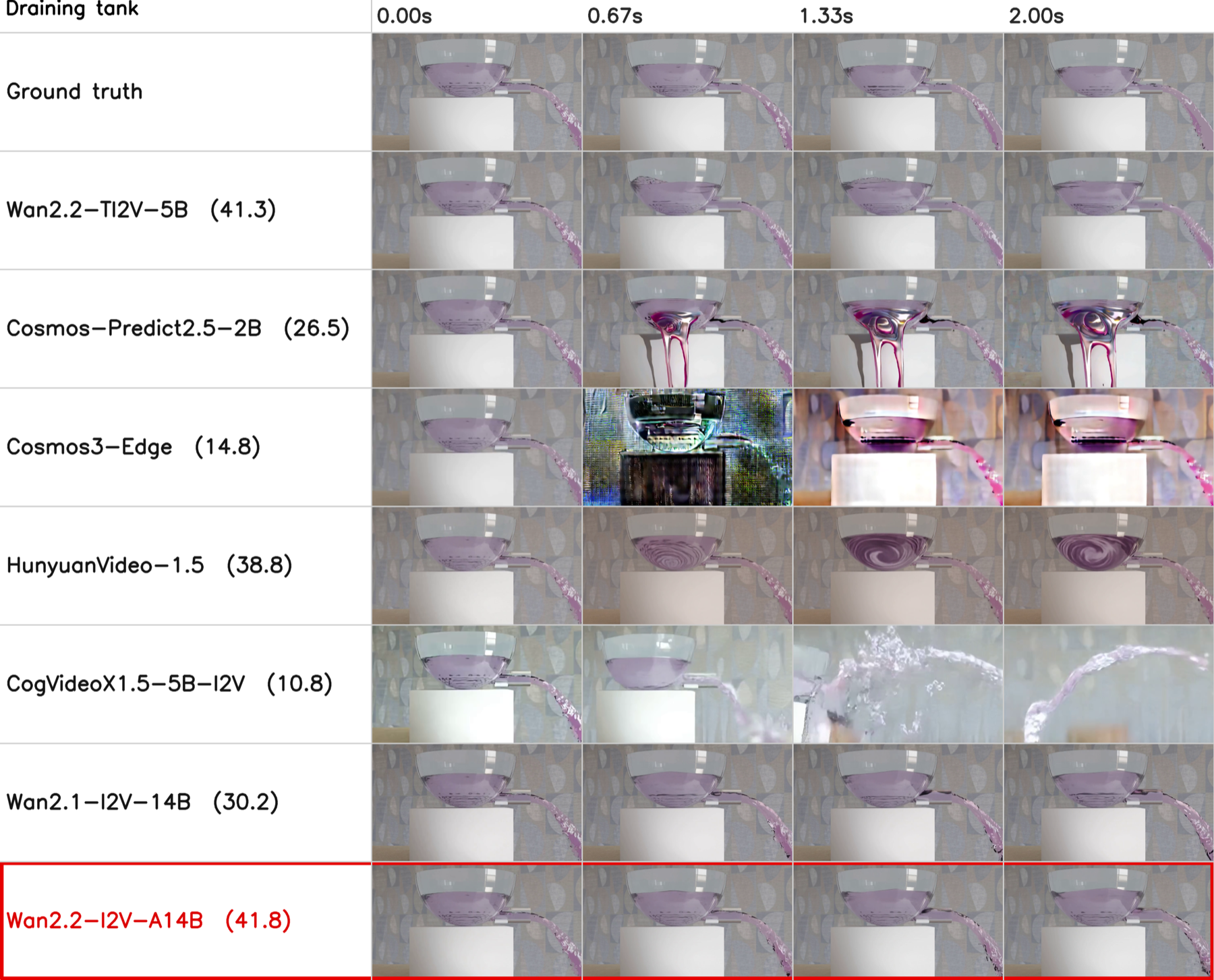}
    \caption{Liquid: draining tank.}\label{fig:qual-liquid}
  \end{subfigure}\hfill
  \begin{subfigure}[t]{0.49\linewidth}\centering
    \includegraphics[width=0.98\linewidth]{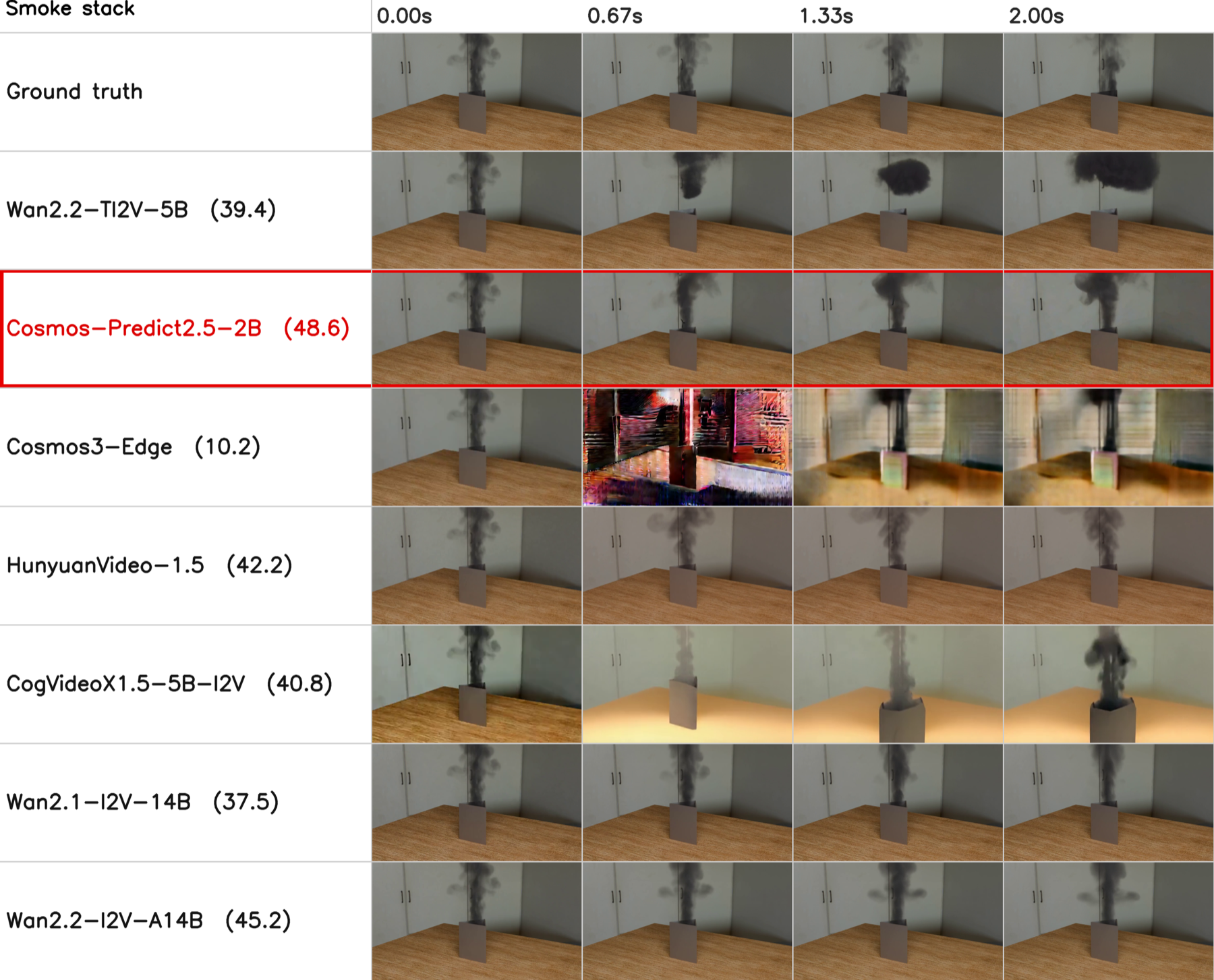}
    \caption{Gas: smoke stack.}\label{fig:qual-smoke}
  \end{subfigure}

  \caption{Qualitative comparison of the seven evaluated models on one scene per material
  category. Each block shows the ground-truth rollout in the top row and the seven generated
  rollouts below it; the four columns are frames at matched reference times (0.00--2.00\,s).
  The best-scoring model of that scene is highlighted in red. 
  }
  \label{fig:qualitative}
  \vspace{-4mm}
\end{figure}

\begin{table}[!t]
\caption{Inference configurations of the evaluated video generation models. }
\label{tab:models}
\centering
\small
\begin{tabular}{lccccc}
\hline
Model & Resolution & Frames & FPS & Steps & CFG \\
\hline
Wan2.2-TI2V-5B        & 1024$\times$576 & 49 & 24 & 30 & 5 \\
Cosmos-Predict2.5-2B  & 1024$\times$576 & 33 & 16 & 36 & 7 \\
Cosmos3-Edge          & 768$\times$432  & 49 & 24 & 20 & 6 \\
HunyuanVideo-1.5      & 1280$\times$720 & 49 & 24 & 12 & 1 \\
CogVideoX1.5-5B-I2V   & 512$\times$288  & 49 & 16 & 30 & 6 \\
Wan2.1-I2V-14B        & 1280$\times$720 & 41 & 16 & 40 & 5 \\
Wan2.2-I2V-A14B       & 1280$\times$720 & 41 & 16 & 40 & 3.5 \\
\hline
\end{tabular}
\end{table}

\endgroup

\begin{figure}[t]
    \centering
    \includegraphics[width=\linewidth]
    {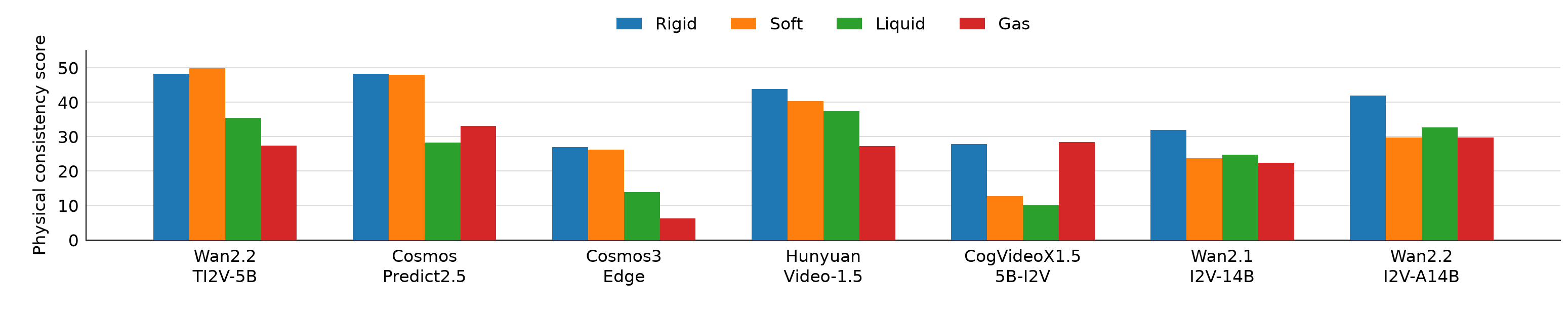}
    \vspace{-2em}
    \caption{
        Performance of seven video generation models across four material categories. 
    }
    \label{fig:model metric statics}
\end{figure}

\begin{table}[!t]
\centering
\small
\caption{Physical consistency on rigid-body and soft-body scenarios (unified total score, \%). Higher is better.
Rigid-body entries use the unified rigid score (rollout IoU, Chamfer, mask-centroid L2 and point ATE);
soft-body entries use the soft-body score. Best results are shown in bold and second-best results are underlined.}
\label{tab:rigid_soft_results}
\setlength{\tabcolsep}{4.5pt}
\resizebox{0.975\linewidth}{!}{
\begin{tabular}{lcccccccc}
\toprule
& \multicolumn{4}{c}{Rigid-body} & \multicolumn{4}{c}{Soft-body} \\
\cmidrule(lr){2-5} \cmidrule(lr){6-9}
Model & Falling Objects & Rolling Objects & Dominoes & Avg.
      & Soft Pad & Cloth (flag) & Rope & Avg. \\
\midrule
Wan2.2-TI2V-5B
& \textbf{42.1} & \textbf{52.3} & \underline{50.6} & \textbf{48.3}
& \underline{76.4} & \textbf{41.4} & \textbf{31.8} & \textbf{49.9} \\

Cosmos-Predict2.5-2B
& \underline{40.9} & \underline{51.8} & \textbf{51.8} & \underline{48.2}
& \textbf{81.1} & 32.2 & 30.3 & \underline{47.9} \\

Cosmos3-Edge
& 25.8 & 16.0 & 39.2 & 27.0
& 51.2 & 6.9 & 20.5 & 26.2 \\

HunyuanVideo-1.5
& 38.9 & 43.0 & 49.8 & 43.9
& 55.7 & \underline{33.9} & \underline{31.6} & 40.4 \\

CogVideoX1.5-5B-I2V
& 24.3 & 24.6 & 34.9 & 27.9
& 19.3 & 11.3 & 7.5 & 12.7 \\

Wan2.1-I2V-14B
& 27.1 & 36.7 & 31.9 & 31.9
& 41.9 & 17.4 & 11.9 & 23.7 \\

Wan2.2-I2V-A14B
& 30.1 & 48.4 & 47.2 & 41.9
& 57.5 & 12.3 & 19.3 & 29.7 \\
\bottomrule
\end{tabular}
}
\end{table}

\begin{table*}[t]
\centering
\small
\caption{Physical consistency on fluid-dynamics scenarios, including
liquid and gas dynamics. Higher is better. Best results are shown in
bold and second-best results are underlined.}
\label{tab:fluid_results}

\setlength{\tabcolsep}{4pt}
\resizebox{0.975\linewidth}{!}{
\begin{tabular}{lccccccc}
\toprule
& \multicolumn{3}{c}{Liquid} &
  \multicolumn{3}{c}{Gas} & \\
\cmidrule(lr){2-4}
\cmidrule(lr){5-7}

Model
& Water Tank
& Draining
& U-Connector
& Smoke Stack
& Impact Smoke
& Flame Heating
& Avg. \\

\midrule
Wan2.2-TI2V-5B       & \textbf{30.7} & \underline{41.3} & \underline{34.5} & 39.4 & \underline{10.1} & 32.6 & \underline{31.4} \\
Cosmos-Predict2.5-2B & 27.5 & 26.5 & 30.9 & \textbf{48.6} & 7.9 & \textbf{43.1} & 30.8 \\
Cosmos3-Edge         & 15.6 & 14.8 & 11.2 & 10.2 & 1.6 & 7.1 & 10.1 \\
HunyuanVideo-1.5     & \underline{28.8} & 38.8 & \textbf{44.5} & 42.2 & 9.7 & 30.0 & \textbf{32.3} \\
CogVideoX1.5-5B-I2V  & 7.3 & 10.8 & 12.0 & 40.8 & \textbf{12.4} & 32.3 & 19.3 \\
Wan2.1-I2V-14B       & 19.0 & 30.2 & 25.1 & 37.5 & 4.5 & 25.2 & 23.6 \\
Wan2.2-I2V-A14B      & 24.3 & \textbf{41.8} & 32.0 & \underline{45.2} & 9.4 & \underline{34.6} & 31.2 \\

\bottomrule
\end{tabular}
}
\end{table*}

\subsection{Main Results}
Figure~\ref{fig:model metric statics} shows material-dependent performance
across the seven models: Wan2.2-TI2V-5B leads on rigid-body and soft-body
scenarios, Cosmos-Predict2.5-2B on gas scenarios, and HunyuanVideo-1.5 on
liquids.
These differences highlight the importance of material-specific evaluation
rather than a single overall ranking.
Tables~\ref{tab:rigid_soft_results}--\ref{tab:fluid_results} report scenario-level
physical consistency scores and category averages for seven models across
rigid-body, soft-body, and fluid dynamics. Liquids and gases are grouped under
\emph{fluid dynamics} for presentation but remain distinct in the benchmark
taxonomy. Higher scores indicate closer agreement with the corresponding
simulation-derived oracle rollouts.

\paragraph{Rigid-body dynamics}
Wan2.2-TI2V-5B obtains the best rigid-body average ($48.3$), leading on
\emph{falling objects} ($42.1$) and \emph{rolling objects} ($52.3$), while
Cosmos-Predict2.5-2B is a close second overall ($48.2$) and takes \emph{dominoes}
($51.8$; Table~\ref{tab:rigid_soft_results}).
\emph{Falling objects} remains the hardest scenario (mean $32.7$ over the seven
models, best score $42.1$), highlighting difficulties in maintaining consistent
trajectories through collisions and subsequent motion.
Cosmos3-Edge and CogVideoX1.5-5B-I2V trail with mean scores of $27.0$ and $27.9$,
respectively.

\paragraph{Soft-body dynamics}
Wan2.2-TI2V-5B achieves the highest mean score ($49.9$;
Table~\ref{tab:rigid_soft_results}), but no model performs consistently well
across all three scenarios. The soft-pad scenario exhibits the largest
inter-model gap ($81.1$ versus $19.3$), highlighting substantial variation
in predicting deformation and elastic response.

\paragraph{Fluid dynamics}
Performance varies substantially across liquid and gas scenarios
(Table~\ref{tab:fluid_results}). HunyuanVideo-1.5 achieves the highest overall
mean ($32.3$), while Cosmos-Predict2.5-2B leads on gas scenarios, scoring
$48.6$ on smoke-stack and $43.1$ on flame-heating. Despite visually plausible
appearance, fluid predictions can accumulate spatial errors over time,
increasingly deviating from the oracle rollout.

\paragraph{Takeaway}
Overall, the results highlight a clear distinction between visual plausibility and physical consistency. Although all evaluated models can generate visually convincing motion, their agreement with the physically grounded oracle varies substantially across scenarios and material classes. The strong variation in model rankings across rigid, soft, and fluid dynamics further indicates that physical capability is multi-dimensional: success on one class of physical phenomena does not imply robust physical prediction in others.

\paragraph{Cross-material comparison}
The reported mean over rigid- and soft-body scenarios is highest for
Wan2.2-TI2V-5B ($49.1$), closely followed by Cosmos-Predict2.5-2B ($48.0$),
and lowest for CogVideoX1.5-5B-I2V ($20.3$). These are descriptive averages:
the material-specific metrics are not calibrated to a common physical-error
scale. The more informative finding is the change in within-category rankings,
which shows that strong reference agreement in one physical regime does not
imply the same relative performance in another. VidPhysOracle therefore
characterizes physical prediction through material-specific performance rather
than a single overall ordering.

\subsection{Comparison with Existing Physical Evaluators}
\label{sec:comparison-physical-evaluators}

Table~\ref{tab:scenario-coverage} compares evaluation setup, material coverage,
and metric design. VBench and VBench-2.0 assess general video quality, with
the latter additionally evaluating physical
consistency~\citep{huang2023vbench,zheng2025vbench2}. VideoPhy and PhyGenBench
target physical interactions without paired reference
videos~\citep{bansal2024videophy,meng2024towards}. In the reported setups,
Physion-Eval and Physics-IQ use reference
videos~\citep{zhang2026physion,Motamed_2026_WACV}, while RigidBench additionally
provides explicit rigid-body measurements~\citep{jain2026rigidbench}.

VidPhysOracle combines simulation-derived references with material-specific
metrics across rigid bodies, soft bodies, liquids, and gases, enabling broader
analysis of observable physical evolution. Entries marked ``/'' indicate
unspecified coverage under our taxonomy, not exclusion of the corresponding
phenomena.

\begin{figure}[http]
    \centering
    \includegraphics[width=1\linewidth]{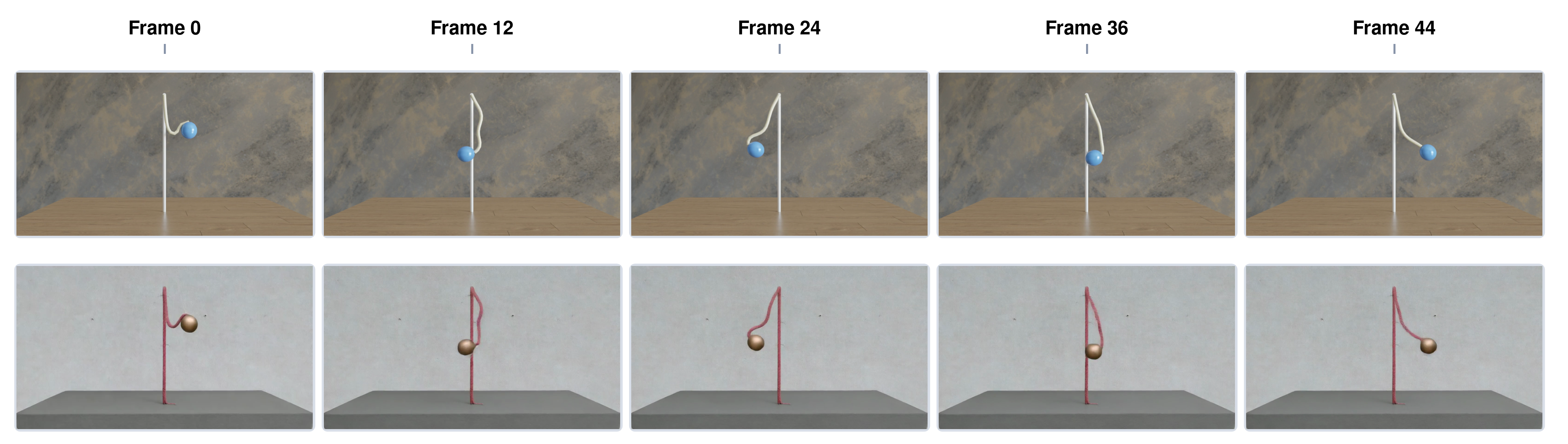}
    \caption{\textbf{Comparison between the source simulation and the appearance-transferred video at matched frames.} 
    \emph{Upper:} Simulation frames. 
    \emph{Lower:} Corresponding frames after appearance transfer. The transfer improves visual realism while preserving the rope deformation, object trajectory, and temporal evolution of the original physical event.}
    \label{fig:rope transfer display}
\end{figure}

\subsection{Does Photorealistic Translation Reduce the Visual Domain Gap?}

Qualitative comparisons suggest that appearance transfer reduces
simulation-specific rendering artifacts.
Liquid scenes exhibit smoother surfaces and more natural transparency,
reflections, and refractions, while rigid-body scenes gain realistic materials,
lighting, and shadows.

Depth conditioning and composition-preserving prompts encourage consistency
in scene layout, viewpoint, and motion, as illustrated by the rope example
(Figure~\ref{fig:rope transfer display}). Paired source and translated videos
therefore support testing whether physical predictions remain robust to
appearance changes. Performance degradation after translation may indicate
reliance on simulation-specific visual cues, although transfer-induced
artifacts remain a potential confound. Appearance transfer thus mitigates the
visual component of the sim-to-real gap, but neither corrects underlying
simulation errors nor guarantees exact structural and temporal preservation.

\subsection{Ablation Studies}
\label{sec:resolution_ablation}

To assess resolution sensitivity independently of physical prediction errors,
we vary spatial resolution while keeping scene content and motion fixed.

\paragraph{Experimental setup}
We select three examples from each of eight scenarios,
yielding $24$ videos and $35$ annotated objects: nine rigid-body, nine
soft-body, and six fluid videos. Each $1920\times1080$ reference is downsampled
to $1280\times720$, $1024\times576$, $768\times432$, $640\times360$, and
$512\times288$, spanning a $14.1\times$ range in pixel count.

We compare two settings. \emph{GT-resampling} uses area-downsampled
ground-truth masks thresholded at $0.5$, isolating rasterization effects.
\emph{SAM2} additionally captures segmentation error by running SAM2.1 Large
independently at each resolution, prompted with the corresponding ground-truth
first-frame mask. All masks are mapped to a common $1920\times1080$ evaluation
canvas and scored over frames $1$--$47$, with frame rate, temporal alignment,
and metric parameters fixed.

\paragraph{Results}
Reducing resolution from 1080p to 288p decreases GT-resampling IoU by
$3.27$, $4.07$, and $1.44$ percentage points for rigid-body, soft-body,
and fluid scenes, respectively (Table~\ref{tab:resolution_iou}).
At 288p, IoUs remain $0.967$, $0.959$, and $0.986$, while centroid errors
remain below $0.05\%$ of image height across categories.
The SAM2 pipeline introduces additional segmentation error but exhibits
similarly modest IoU reductions of $3.70$, $3.71$, and $2.67$ percentage
points. These results indicate limited resolution sensitivity for the
evaluated spatial metrics under fixed motion and common-canvas alignment.

\begin{table}[t]
\centering
\small
\caption{Resolution ablation of Mask IoU. All lower-resolution videos are generated from the same 1080p reference. $\Delta$ denotes the absolute change from 1080p to 288p.}
\label{tab:resolution_iou}
\resizebox{0.95\linewidth}{!}{
\begin{tabular}{llccccccc}
\toprule
Category & Mask source & 1080p & 720p & 576p & 432p & 360p & 288p & $\Delta$ \\
\midrule
Rigid & GT resampling & 1.0000 & 0.9874 & 0.9843 & 0.9776 & 0.9762 & 0.9673 & -0.0327 \\
Soft  & GT resampling & 1.0000 & 0.9835 & 0.9790 & 0.9720 & 0.9690 & 0.9593 & -0.0407 \\
Fluid & GT resampling & 1.0000 & 0.9945 & 0.9928 & 0.9905 & 0.9895 & 0.9856 & -0.0144 \\
\midrule
Rigid & SAM2 & 0.9749 & 0.9637 & 0.9563 & 0.9463 & 0.9451 & 0.9379 & -0.0370 \\
Soft  & SAM2 & 0.9703 & 0.9624 & 0.9528 & 0.9431 & 0.9399 & 0.9332 & -0.0371 \\
Fluid & SAM2 & 0.9533 & 0.9532 & 0.9465 & 0.9339 & 0.9308 & 0.9266 & -0.0267 \\
\bottomrule
\end{tabular}
}
\end{table}

\paragraph{Resolution sensitivity of physical metrics}
At 288p, GT-resampling retains soft-body and fluid scores of $98.49/100$
and $93.60/100$, respectively. Across resolutions, fluid occupancy FSS
exceeds $0.9998$ at $0.02H$ and $0.9999$ at $0.10H$, while projected-area
curve MAE remains below $2\times10^{-4}$. By comparison, rigid-body SSIM
decreases from $0.996$ to $0.923$. These results support limited resolution
sensitivity of the evaluated physical observables, although changes in
differently scaled metrics are not directly comparable.

\paragraph{Scale-aware boundary tolerance}
On six fluid scenes, increasing the boundary tolerance improves robustness
to rasterization (Table~\ref{tab:boundary_bandwidth}). At 288p, a fixed
5-pixel band yields Boundary IoU of $0.729$, compared with $0.962$ using
$2\%D$, where $D$ is the evaluation-canvas diagonal.
This tolerance retains sensitivity to localization errors: translating
the original 1080p masks by $11$ pixels reduces Boundary IoU to $0.790$,
a score drop $5.53\times$ larger than that caused by downsampling.
These results support scale-aware tolerances for balancing rasterization
robustness with sensitivity to spatial errors.

\begin{table}[t]
\centering
\small
\caption{Boundary IoU under different boundary tolerances on fluid scenes. $D$ denotes the diagonal length of the common $1920\times1080$ evaluation canvas. The last column introduces a genuine localization error by translating the 1080p masks by 11 pixels.}
\label{tab:boundary_bandwidth}
\resizebox{0.95\linewidth}{!}{
\begin{tabular}{lccccccc}
\toprule
Boundary tolerance & 1080p & 720p & 576p & 432p & 360p & 288p & 11-px shift \\
\midrule
5 px ($0.005H$)       & 1.0000 & 0.8907 & 0.8557 & 0.8116 & 0.7940 & 0.7289 & 0.2013 \\
11 px ($0.01H$)       & 1.0000 & 0.9462 & 0.9287 & 0.9051 & 0.8958 & 0.8606 & 0.3704 \\
$1\%D$                & 1.0000 & 0.9716 & 0.9626 & 0.9499 & 0.9448 & 0.9253 & 0.6223 \\
$2\%D$                & 1.0000 & 0.9857 & 0.9812 & 0.9745 & 0.9721 & 0.9620 & 0.7899 \\
\bottomrule
\end{tabular}
}
\vspace{-2mm}
\end{table}

\paragraph{Discussion}
The ablation supports approximate resolution independence of the principal spatial and scale-normalized physical metrics over the tested 288p--1080p range. However, this property does not hold equally for every diagnostic. Narrow-band boundary metrics remain sensitive to rasterization, and event timing may vary when a threshold crossing occurs near a frame boundary; for example, the soft-body event-time MAE reaches $0.253$\,s at 288p under GT resampling. We therefore do not claim strict resolution invariance for every metric. Instead, the results suggest that videos generated at different resolutions can be compared reliably when spatial predictions are mapped to a common coordinate system and pixel-scale tolerances are normalized by image size.
\vspace{-3mm}

\newpage

\section{Fine-Tuning with VidPhysOracle}

\begin{wrapfigure}{r}{0.4\textwidth}
    \vspace{-6mm}
    \centering
    \includegraphics[width=\linewidth]{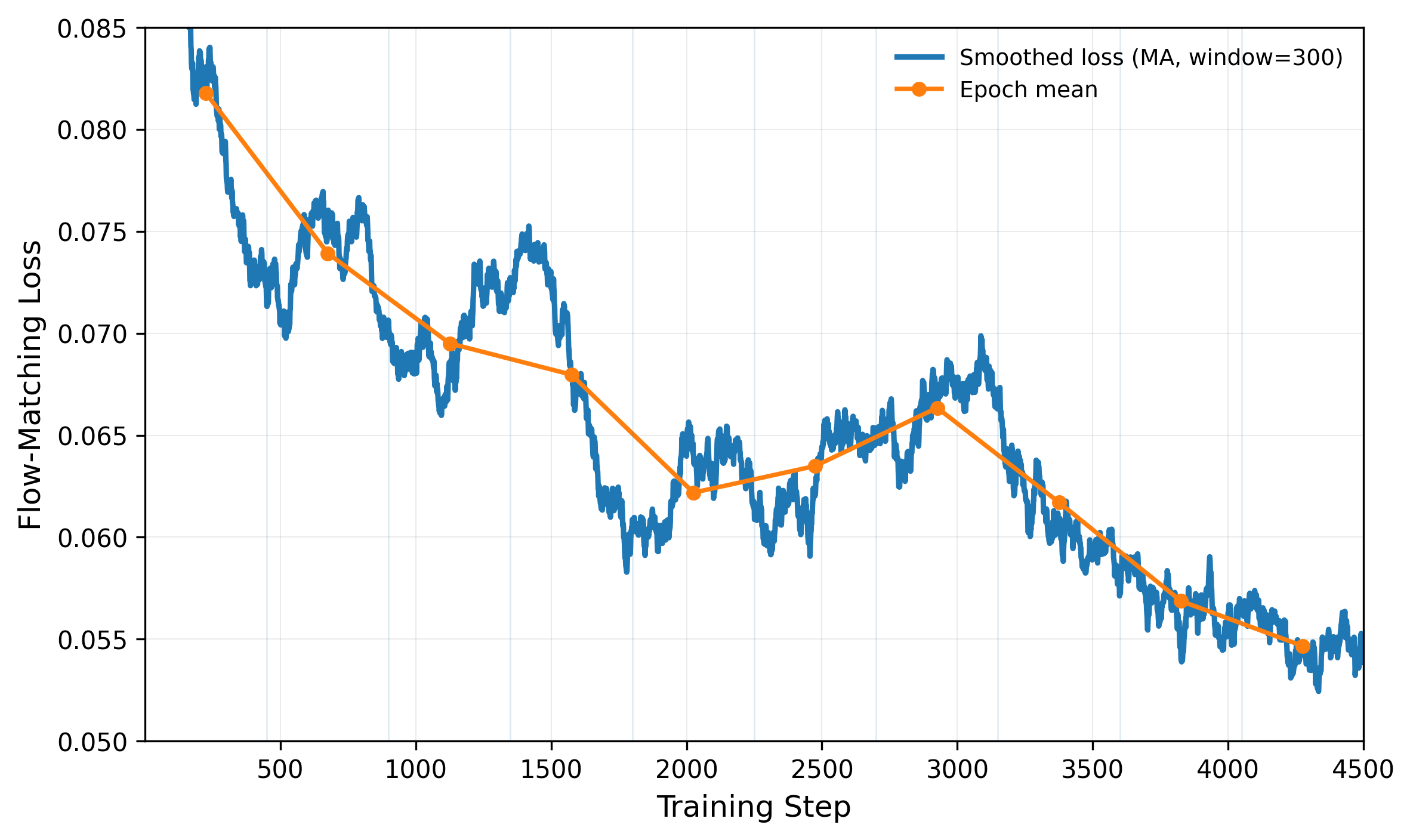}
    \caption{Smoothed flow-matching loss during LoRA fine-tuning.}
    \label{fig:lora-loss}
    \vspace{-10mm}
\end{wrapfigure}
\begin{figure*}[http]
    \centering

    \begin{tabular}{c@{\hspace{2pt}}c@{\hspace{2pt}}c@{\hspace{2pt}}c@{\hspace{2pt}}c@{\hspace{2pt}}c@{\hspace{2pt}}c}
        &
        \small Frame 0 &
        \small Frame 9 &
        \small Frame 18 &
        \small Frame 27 &
        \small Frame 36 &
        \small Frame 45
        \\[2pt]

        \rotatebox{90}{\small Base} &
        \includegraphics[width=0.145\textwidth]{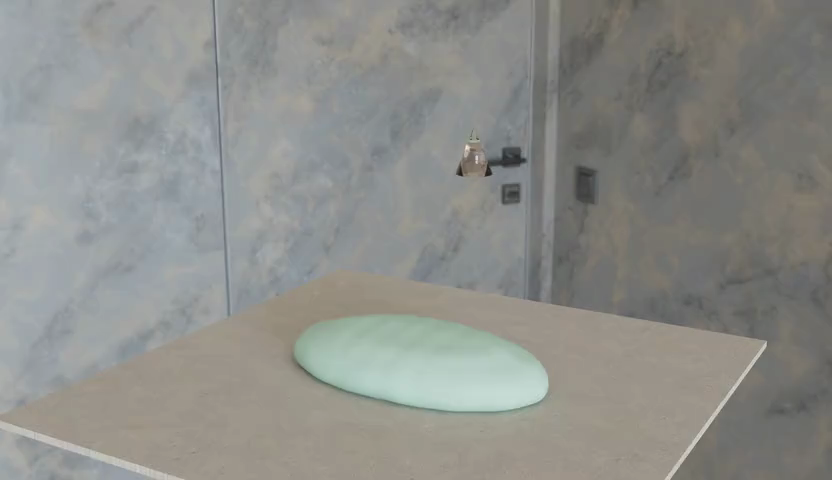} &
        \includegraphics[width=0.145\textwidth]{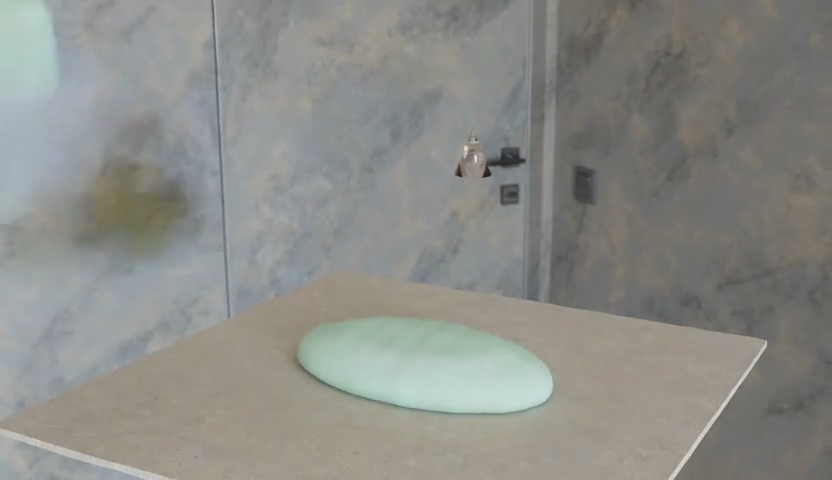} &
        \includegraphics[width=0.145\textwidth]{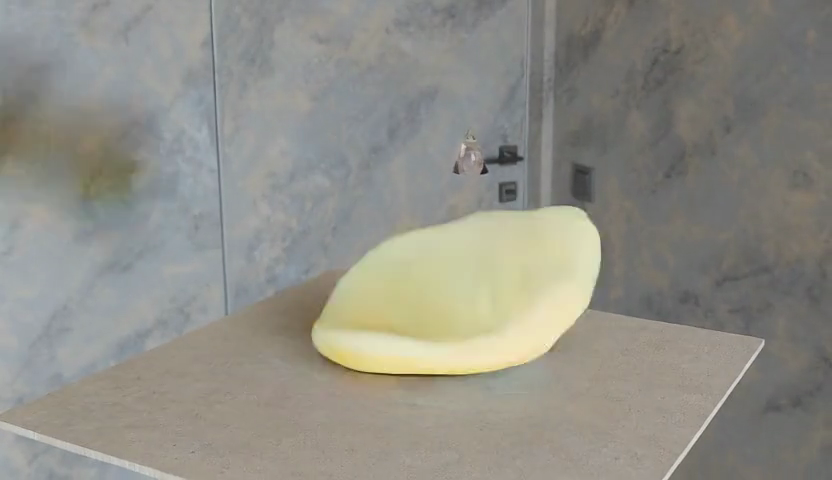} &
        \includegraphics[width=0.145\textwidth]{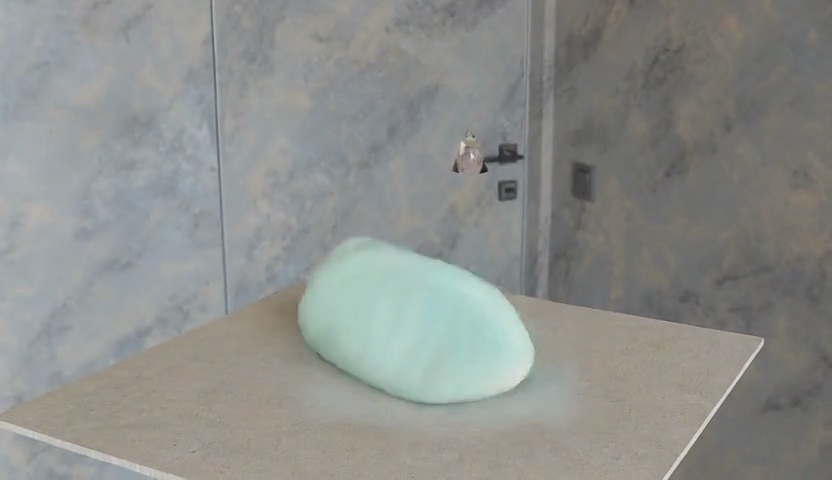} &
        \includegraphics[width=0.145\textwidth]{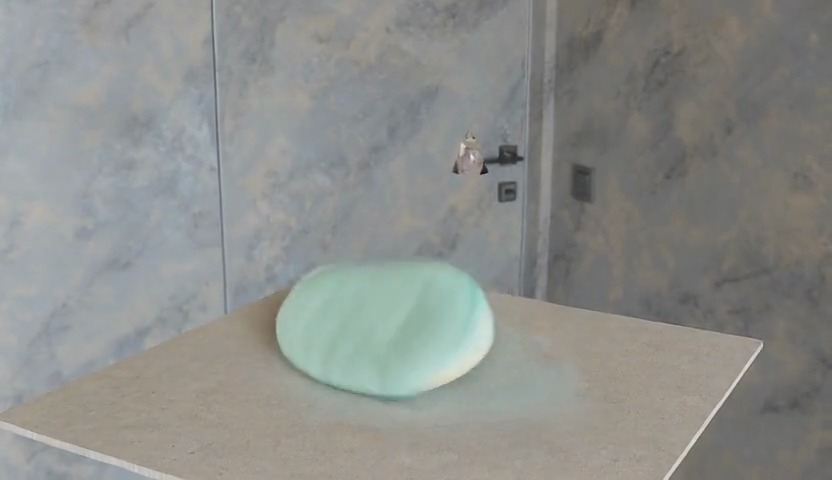} &
        \includegraphics[width=0.145\textwidth]{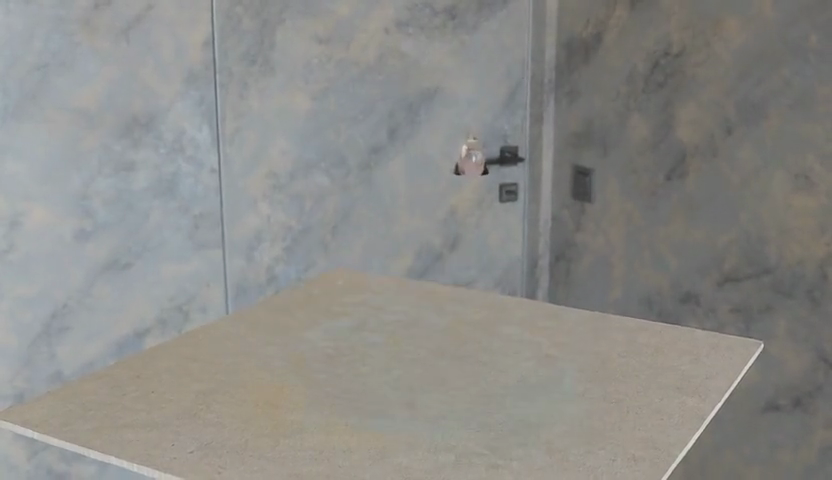}
        \\[2pt]

        \rotatebox{90}{\small LoRA} &
        \includegraphics[width=0.145\textwidth]{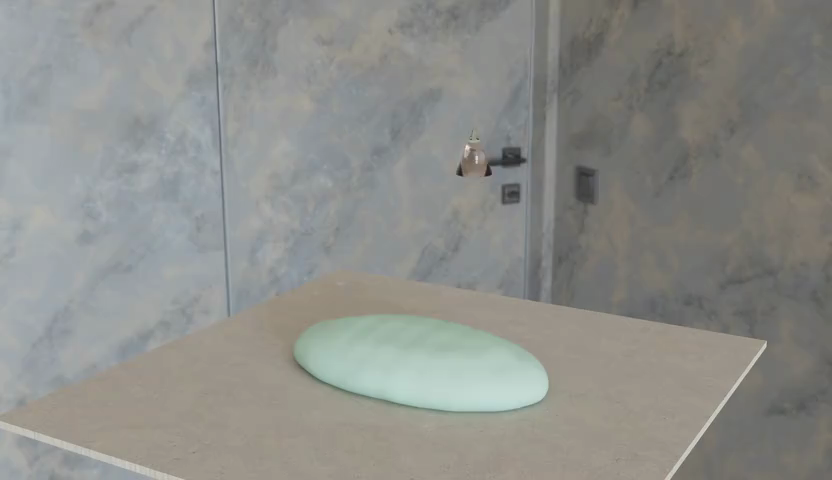} &
        \includegraphics[width=0.145\textwidth]{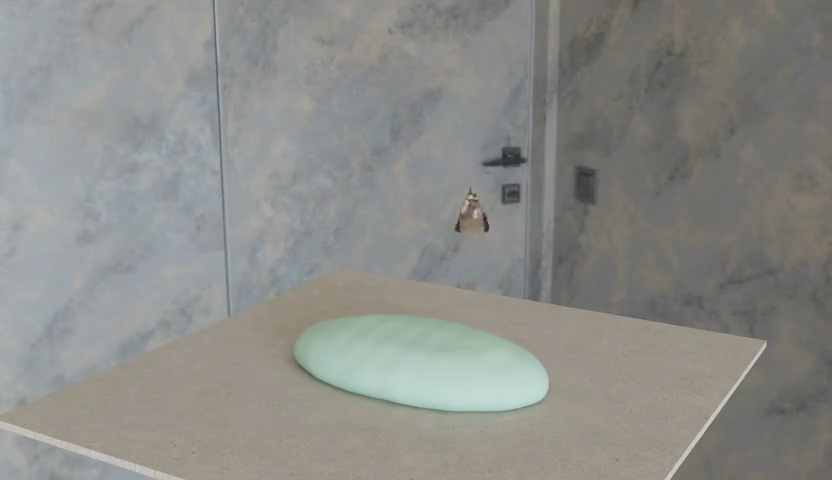} &
        \includegraphics[width=0.145\textwidth]{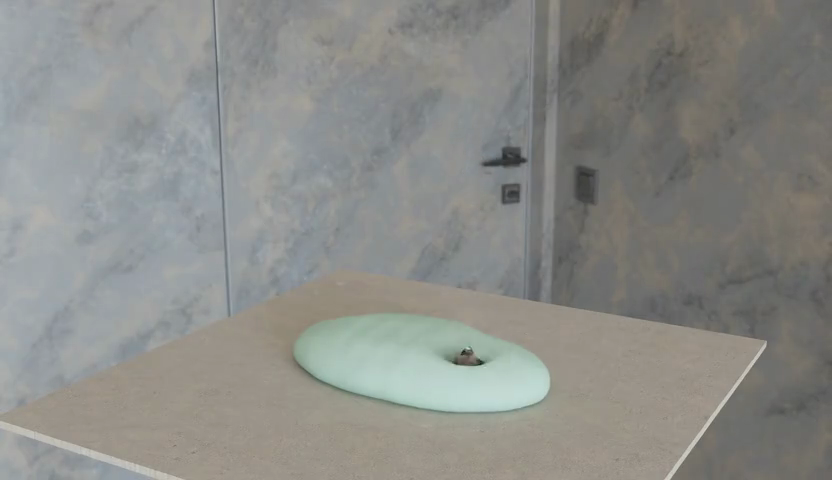} &
        \includegraphics[width=0.145\textwidth]{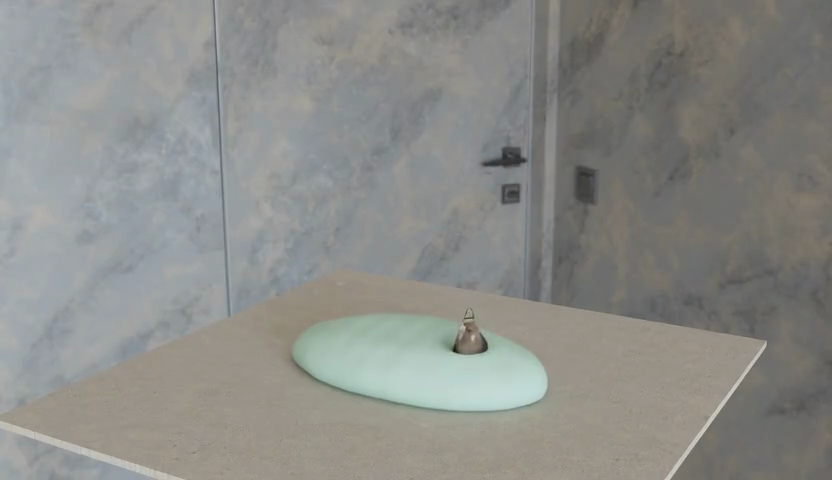} &
        \includegraphics[width=0.145\textwidth]{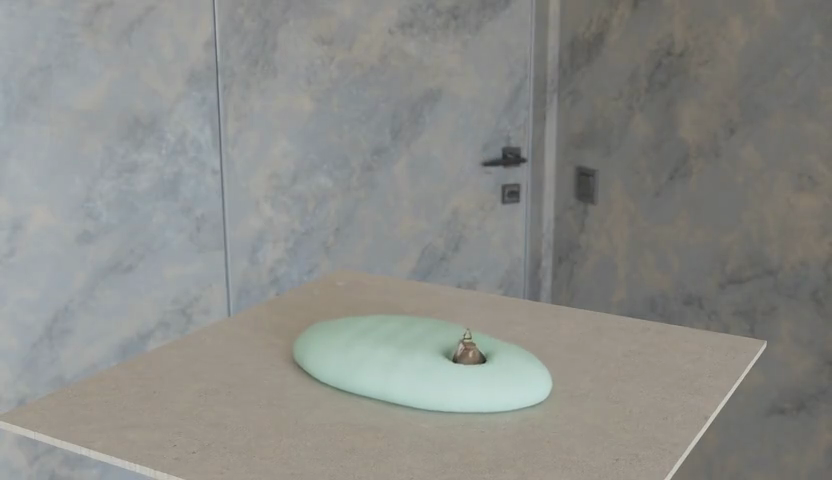} &
        \includegraphics[width=0.145\textwidth]{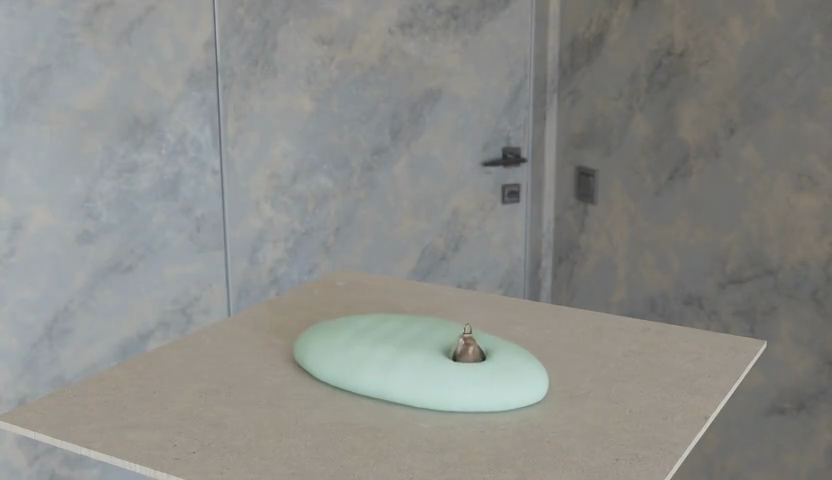}
    \end{tabular}

    \caption{
    Qualitative comparison between the base Wan~2.2 TI2V~5B model
    and the LoRA fine-tuned model on a soft-body scene.
    Each column shows the same temporal frame for the two models.
    }
    \label{fig:lora-qualitative}
\end{figure*}

\vspace{-3mm}
To assess VidPhysOracle as a training resource, we fine-tune
Wan~2.2 TI2V~5B with LoRA on two soft-body scenarios.
The training loss decreases overall (Figure~\ref{fig:lora-loss}).
We compare the adapted model (\textbf{LoRA}) with the original
(\textbf{Base}) on $128$ samples from
\texttt{falling\_objects\_on\_soft\_pad} using our soft-body metrics.
Table~\ref{tab:lora-softbody} and Figure~\ref{fig:lora-qualitative}
present quantitative and qualitative comparisons.

{\begin{table*}[t]
\centering
\scriptsize
\setlength{\tabcolsep}{4pt}
\renewcommand{\arraystretch}{1.25}

\caption{
\textbf{Effect of LoRA adaptation on Wan~2.2 TI2V~5B.}
Comparison between the base and LoRA-adapted models on 128
transfer-conditioned soft-pad instances at $1024\times576$ resolution.
Both models are evaluated against the corresponding raw simulation masks.
$\Delta$ denotes LoRA minus Base.
}
\label{tab:lora-softbody}
\resizebox{0.95\linewidth}{!}{
\begin{tabular}{@{}lccc@{\hspace{14pt}}lccc@{}}
\toprule
\multicolumn{4}{c}{\textbf{Physical consistency scores}}
&
\multicolumn{4}{c}{\textbf{Rollout and geometric metrics}}
\\
\cmidrule(lr){1-4}
\cmidrule(lr){5-8}

Metric & Base & LoRA & $\Delta$
&
Metric & Base & LoRA & $\Delta$
\\
\midrule

Soft-body total $\uparrow$
& 64.02 & \textbf{89.56} & +25.54
&
Rollout IoU $\uparrow$
& 0.6474 & \textbf{0.8775} & +0.2301
\\

Geometry $\uparrow$
& 0.6071 & \textbf{0.8643} & +0.2572
&
Boundary Chamfer / H $\downarrow$
& 0.0771 & \textbf{0.0071} & -0.0700
\\

Trajectory $\uparrow$
& 0.6615 & \textbf{0.9446} & +0.2831
&
Boundary HD95 / H $\downarrow$
& 0.1448 & \textbf{0.0379} & -0.1069
\\

Deformation $\uparrow$
& 0.6180 & \textbf{0.8646} & +0.2466
&
Centroid distance / H $\downarrow$
& 0.0970 & \textbf{0.0058} & -0.0912
\\

Dynamics $\uparrow$
& 0.6319 & \textbf{0.9033} & +0.2715
&
Object missing rate $\downarrow$
& 0.0226 & \textbf{0.0000} & -0.0226
\\

Integrity $\uparrow$
& 0.9306 & \textbf{0.9905} & +0.0599
&
& & &
\\

\bottomrule
\end{tabular}
}
\end{table*}}

\subsection{Training Data}
We construct the fine-tuning set from two soft-body simulation
scenarios: \texttt{falling\_ball\_on\_soft\_cube}, which is used
only for this fine-tuning study and is not included in the released
dataset, and \texttt{hanging\_soft\_rope}. Each scenario contains 128 videos,
resulting in 256 videos in total. 

Notably, the evaluation on
\texttt{falling\_objects\_on\_soft\_pad} is conducted on a different
soft-body scenario from those used for fine-tuning. The substantial
performance improvement observed on this scenario suggests that the
adaptation is not limited to reproducing the exact training setup,
but can transfer to related soft-body interactions with different
scene configurations.

We independently split each scenario using a fixed random seed
(\texttt{seed}=42) and a training fraction of 0.7. This results in
90 training videos and 38 held-out videos per scenario, or 180
training videos and 76 held-out videos in total. The training and
held-out subsets contain no overlapping instances.

Each training video is associated with a text prompt and a scenario
identifier. Since Wan 2.2 TI2V is an image-conditioned video
generation model, the first frame of each video is used as the image
condition.

We use one fixed prompt for each scenario:

\begin{quote}
\small
\textit{A rigid sphere falls under gravity onto the soft cube,
compressing and deforming the cube while the camera remains fixed.}
\end{quote}

and

\begin{quote}
\small
\textit{A soft rope fixed at its upper end swings and deforms under
gravity while the camera remains fixed.}
\end{quote}

During training, videos are processed at a resolution of
$640\times352$ with 45 frames per sample. We set
\texttt{dataset\_repeat}=10, which repeats the 180 unique training
videos within each epoch rather than introducing additional
independent samples.

\subsection{LoRA Implementation}
We fine-tune Wan~2.2 TI2V~5B using Low-Rank Adaptation (LoRA), implemented
with DiffSynth-Studio and Hugging Face Accelerate under the standard
flow-matching objective. Rank-$32$ adapters target the diffusion
transformer's attention projections (\texttt{q}, \texttt{k}, \texttt{v},
\texttt{o}) and feed-forward layers (\texttt{ffn.0}, \texttt{ffn.2}),
while all pretrained parameters remain frozen.

Training starts from the pretrained checkpoint without adapter warm-starting
or checkpoint resumption. Gradient checkpointing reduces memory consumption.
We save only adapter parameters; inference therefore requires both the
pretrained model and the trained adapters.
Figure~\ref{fig:lora-qualitative} compares the base and adapted models
using time-aligned frames, illustrating differences in predicted motion
and deformation on a soft-body scene.

\subsection{Training Configuration}
We train on four NVIDIA A800-SXM4-80GB GPUs using distributed data
parallelism with Hugging Face Accelerate. The per-device batch size is one,
with one gradient-accumulation step, giving an effective global batch size
of four. We use AdamW with a learning rate of $10^{-4}$ and weight decay
of $0.01$. The learning-rate scheduler is configured as \texttt{ConstantLR}.
Training uses BF16 precision; model and optimizer CPU offloading, FP8, and
quantization are disabled.

We train for ten epochs. With 180 distinct training videos and
\texttt{dataset\_repeat}=10, each epoch presents 1,800 samples and comprises
450 optimizer steps. The complete run therefore comprises 4,500 optimizer
steps. LoRA checkpoints are saved every 100 steps, and the final
\texttt{step-4500.safetensors} checkpoint is used for evaluation.

\subsection{Evaluation Protocol}
\label{app:lora-evaluation}

\paragraph{Evaluation data}
We compare the base and LoRA-adapted models on 128 instances
of \texttt{falling\_objects\_on\_soft\_pad}
(indices 0000--0127), a scenario excluded from fine-tuning.
These instances are separate from the 76 held-out videos
of the two training scenarios.
For source instance $i$, we select appearance variant
$i \bmod 8$ and use the first frame of its
appearance-translated video as the image condition.
The $1280\times704$ image is padded with eight black pixels
at both the top and bottom before model preprocessing.

\paragraph{Paired inference}
Base and LoRA receive identical conditioning images,
positive and negative prompts, and random seeds.
Both use the DiffSynth-Studio \texttt{WanVideoPipeline}
with seed $42+i$ for source instance $i$.
Inference generates 49 frames at 24~fps and
$1024\times576$ resolution, using 30 sampling steps,
classifier-free guidance 5.0, and sigma shift 5.0.
We use BF16 precision, CPU-generated initial noise,
and tiled VAE processing with tile size $(30,52)$
and stride $(15,26)$.
The adapted model uses the final step-4500 checkpoint
with LoRA scale 1.0.

The positive prompt is:
\begin{quote}
\small
Continue immediately from the first frame with a fixed camera.
The existing rigid objects fall onto the soft pad, deform it,
rebound, and settle. Preserve the objects, pad, materials,
background, lighting, shapes, sizes, colors, and object count.
Do not add or remove anything.
\end{quote}

The negative prompt is:
\begin{quote}
\small
static image, frozen motion, camera movement, zoom, pan,
new objects, changed scene layout, changed geometry, text,
subtitles, watermark, flicker, severe blur, low resolution,
unrealistic fluid, melting glass, extra poles, extra pipes,
extra flags, duplicated objects, violent shaking, jump cuts
\end{quote}

\paragraph{Physical reference and measurement}
Both models are evaluated against the corresponding raw
simulation masks of the soft pad (object ID~1).
The appearance-translated RGB video is not used as the
physical reference.
Predicted soft-pad regions are extracted using SAM~2.1
Hiera Large initialized with the reference first-frame mask.
Predictions are mapped to the $1920\times1080$ reference
image plane using a fixed letterbox mapping, without
per-frame registration or temporal warping.
References contain 48 frames at 24~fps.
Rollout measurements exclude the conditioning frame and
evaluate frames 1--47; the additional generated frame
is outside the reference interval.

\paragraph{Aggregation and interpretation}
Metrics are computed per instance and averaged equally
over the 128 paired instances.
Table\ref{tab:lora-softbody} reports $\Delta$ as the mean paired difference
between LoRA and Base.
These metrics measure agreement with the visible soft-pad
evolution and do not separately score the trajectories
of the falling rigid objects.
Table~\ref{tab:lora-softbody}  represents a separate paired adaptation experiment
under the settings specified here; its Base score is not
a reproduction of the Soft Pad entry in Table\ref{tab:rigid_soft_results}.

\section{Conclusion}
\label{sec:conclusion}

We presented VidPhysOracle, a simulation-grounded benchmark and video dataset
for evaluating physical prediction across rigid bodies, soft bodies, liquids,
gases, and their interactions. Controlled oracle rollouts shift evaluation
from visual plausibility to fidelity to specified physical processes.
Our material-aware metrics combine object geometry, surface-point motion,
deformation response, and visible-support evolution to diagnose complementary
prediction errors. Temporal support comparison further penalizes frozen
predictions when reference support changes, even under substantial spatial
overlap. Simulation-derived annotations and photorealistic appearance variants
support both benchmarking and physics-aware fine-tuning. Together, these
contributions connect controlled reference generation, interpretable evaluation,
and model adaptation to advance physically grounded video world modeling.

Our metrics assess two-dimensional observations rather than complete physical
states. Future work could reconstruct velocity, density, and deformation fields
for equation-based validation while accounting for reconstruction uncertainty.
Appearance transfer remains less reliable for smoke and some liquid scenarios,
limiting their photorealistic coverage. Improving transfer fidelity and expanding
these subsets would support broader evaluation and physics-aware training.

%% file: entity_dsl_appendix.tex
\section{Entity DSL Settings}
\label{app:scenario-details}

\begin{figure}[!t]
    \centering
    \includegraphics[width=1.0\textwidth]{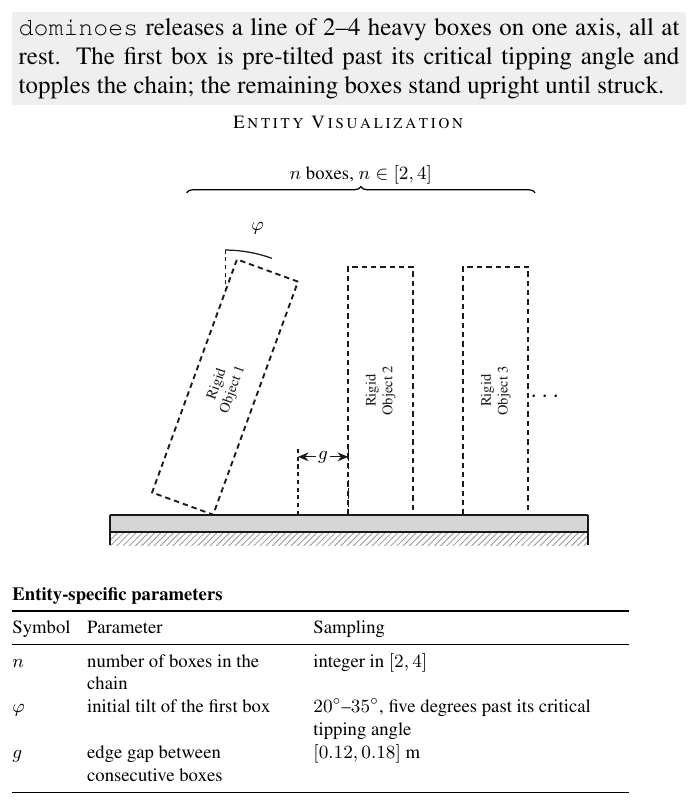}
    \caption{Rigid-body scenarios designed in VidPhysOracle.
    Scene 1: Dominoes.}
    \label{fig:scene-dominoes}
\end{figure}

\begin{figure}[!t]
    \centering
    \includegraphics[width=1.0\textwidth]{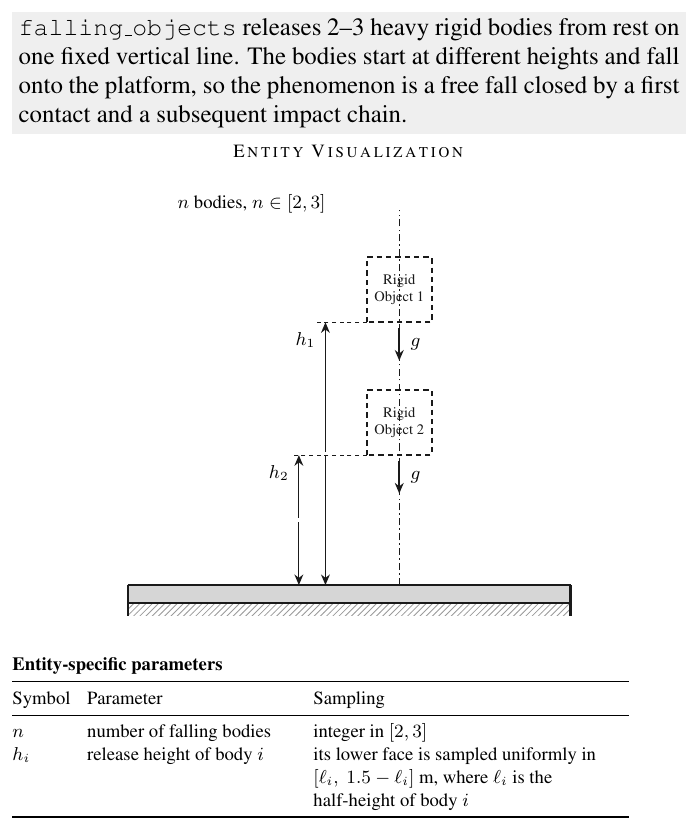}
    \caption{Rigid-body scenarios designed in VidPhysOracle.
    Scene 2: Falling objects.}
    \label{fig:scene-falling-objects}
\end{figure}

\begin{figure}[!t]
    \centering
    \includegraphics[width=1.0\textwidth]{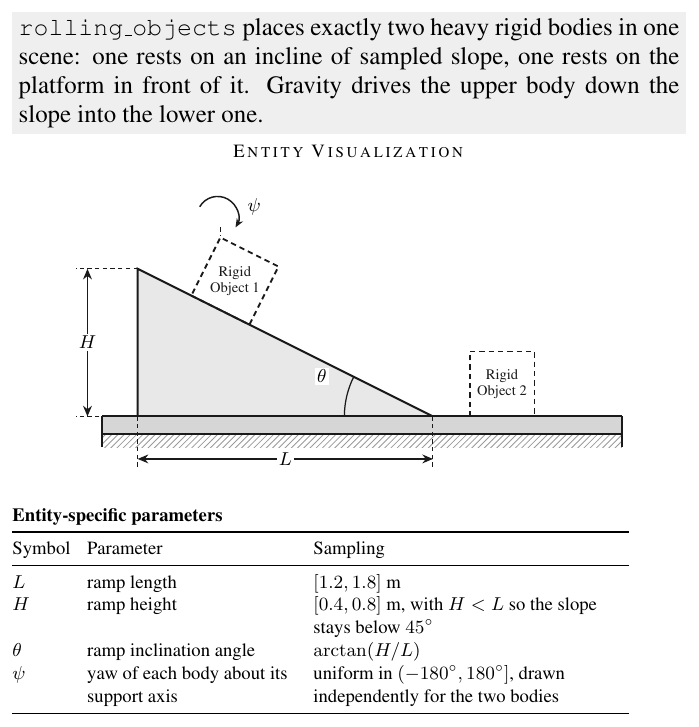}
    \caption{Rigid-body scenarios designed in VidPhysOracle.
    Scene 3: Rolling objects.}
    \label{fig:scene-rolling-objects}
\end{figure}

\begin{figure}[!t]
    \centering
    \includegraphics[width=1.0\textwidth]{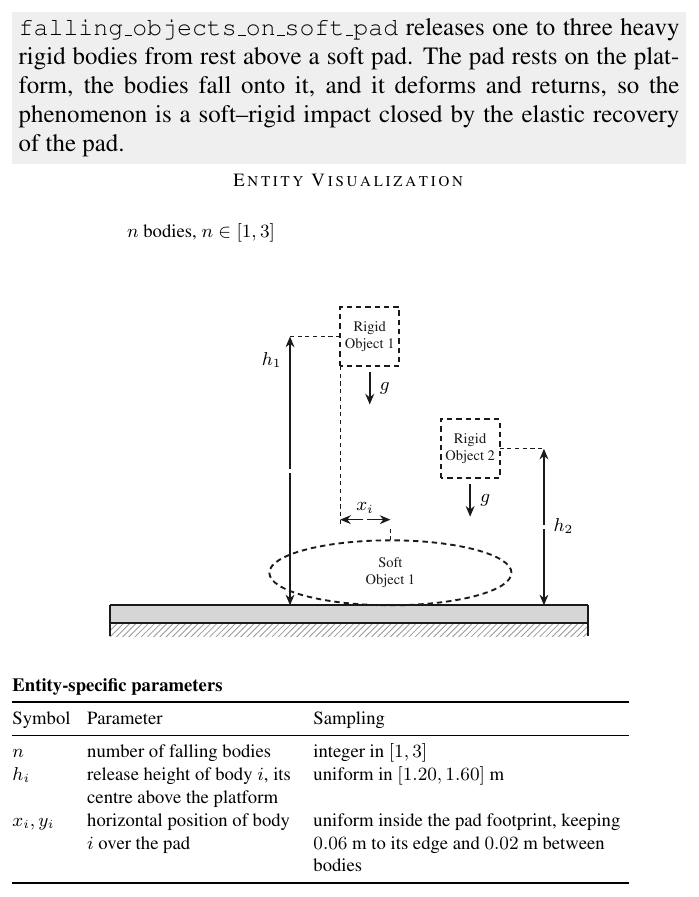}
    \caption{Soft-body scenarios designed in VidPhysOracle.
    Scene 4: Falling objects on a soft pad.}
    \label{fig:scene-soft-pad}
\end{figure}

\begin{figure}[!t]
    \centering
    \includegraphics[width=1.0\textwidth]{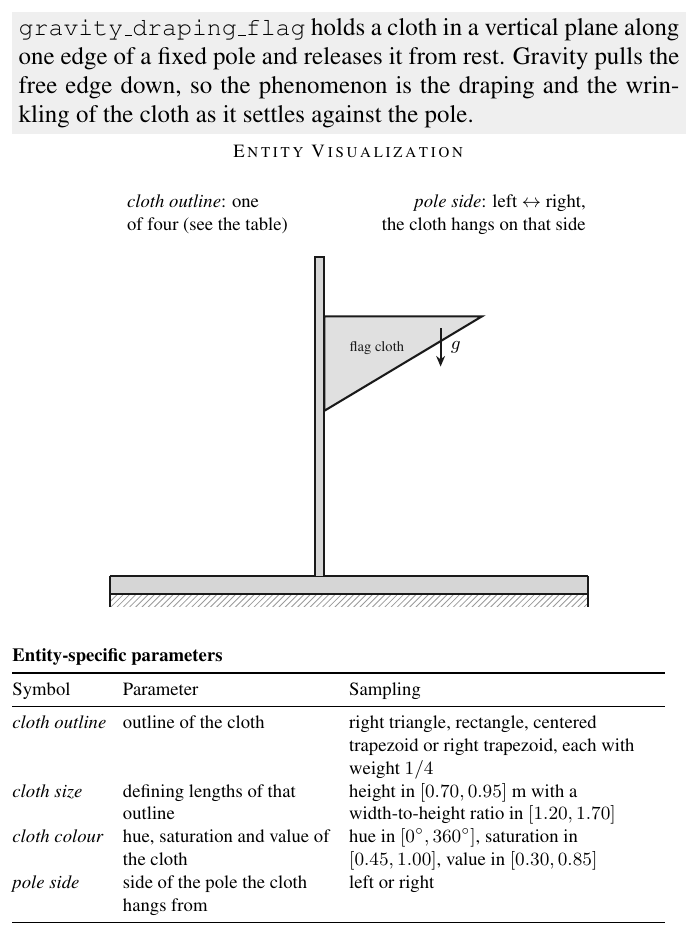}
    \caption{Soft-body scenarios designed in VidPhysOracle.
    Scene 5: Gravity draping flag.}
    \label{fig:scene-draping-flag}
\end{figure}

\begin{figure}[!t]
    \centering
    \includegraphics[width=1.0\textwidth]{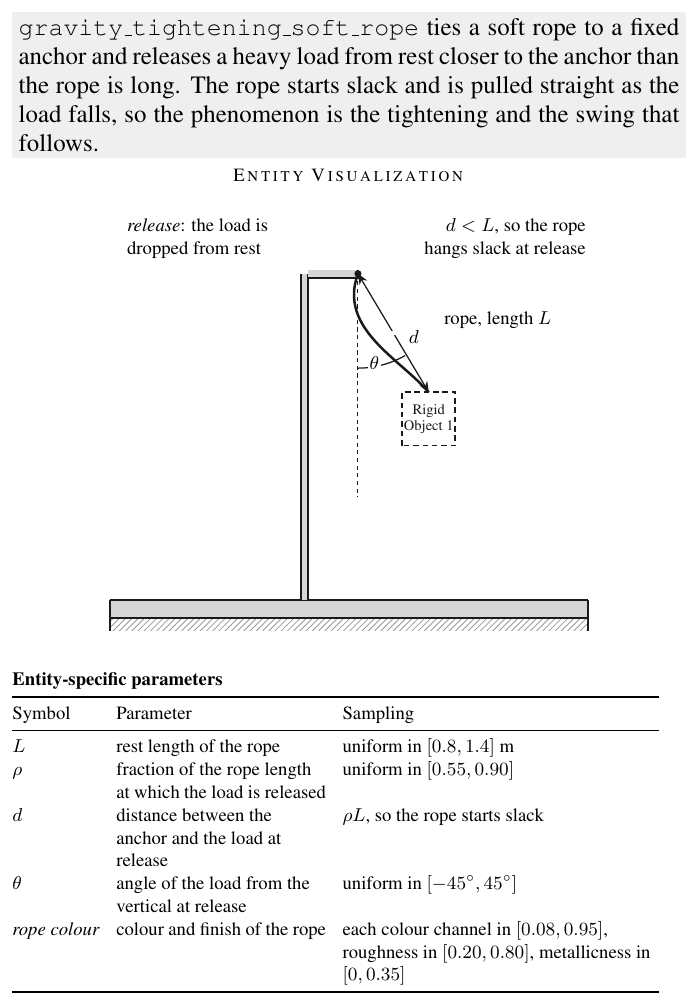}
    \caption{Soft-body scenarios designed in VidPhysOracle.
    Scene 6: Gravity tightening soft rope.}
    \label{fig:scene-soft-rope}
\end{figure}

\begin{figure}[!t]
    \centering
    \includegraphics[width=1.0\textwidth]{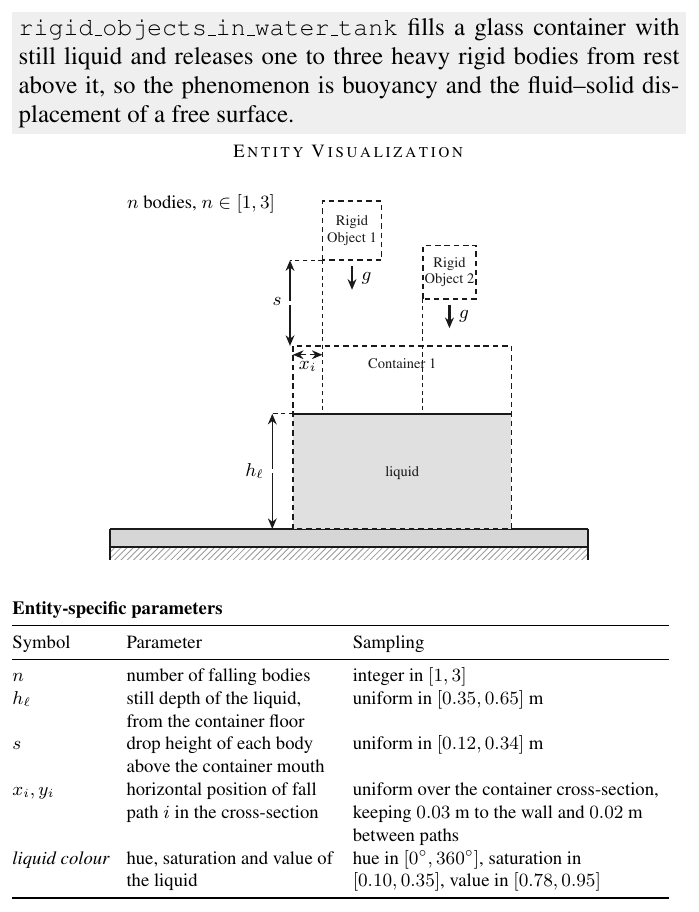}
    \caption{Liquid scenarios designed in VidPhysOracle.
    Scene 7: Rigid objects in a water tank.}
    \label{fig:scene-water-tank}
\end{figure}

\begin{figure}[!t]
    \centering
    \includegraphics[width=1.0\textwidth]{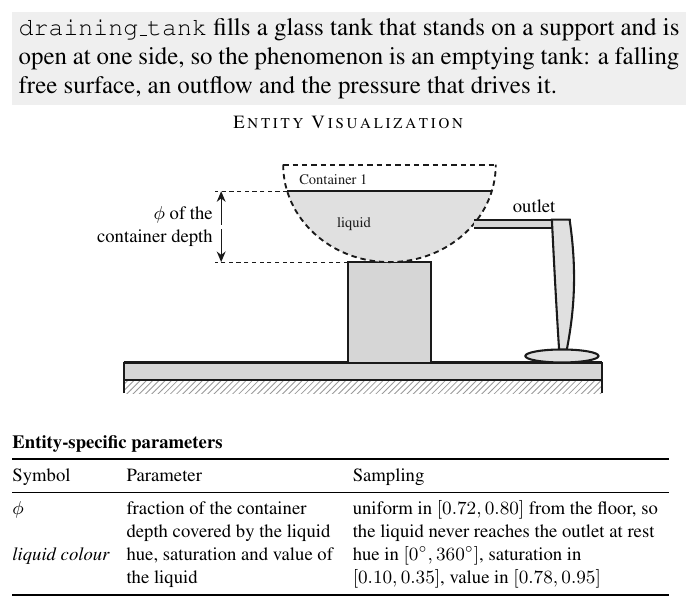}
    \caption{Liquid scenarios designed in VidPhysOracle.
    Scene 8: Draining tank.}
    \label{fig:scene-draining-tank}
\end{figure}

\begin{figure}[!t]
    \centering
    \includegraphics[width=1.0\textwidth]{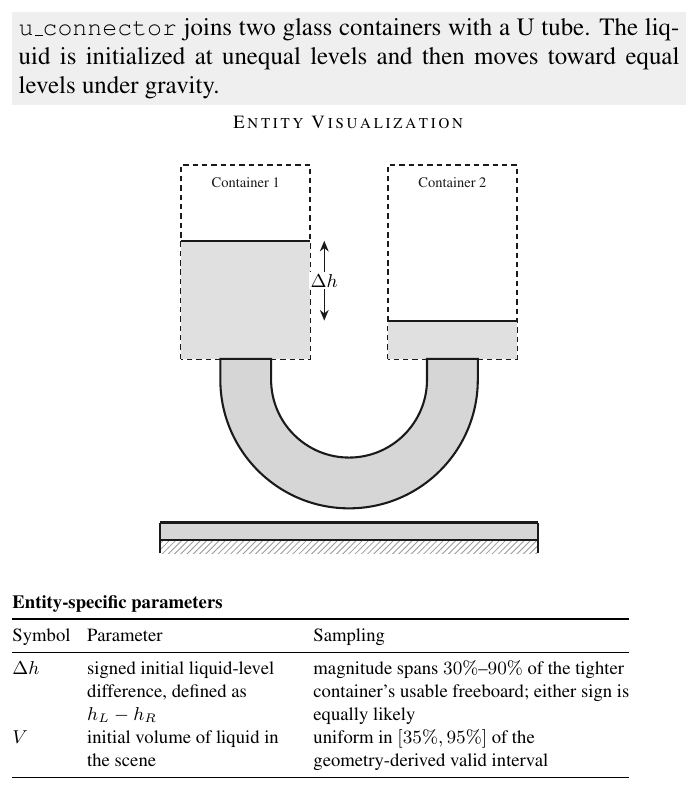}
    \caption{Liquid scenarios designed in VidPhysOracle.
    Scene 9: U-connector.}
    \label{fig:scene-u-connector}
\end{figure}

\begin{figure}[!t]
    \centering
    \includegraphics[width=1.0\textwidth]{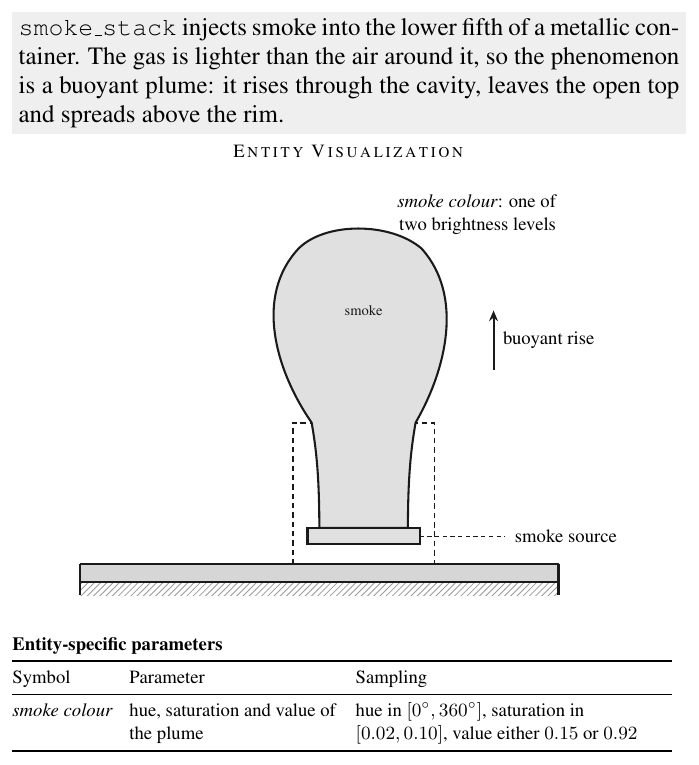}
    \caption{Gas scenarios designed in VidPhysOracle.
    Scene 10: Smoke stack.}
    \label{fig:scene-smoke-stack}
\end{figure}

\begin{figure}[!t]
    \centering
    \includegraphics[width=1.0\textwidth]{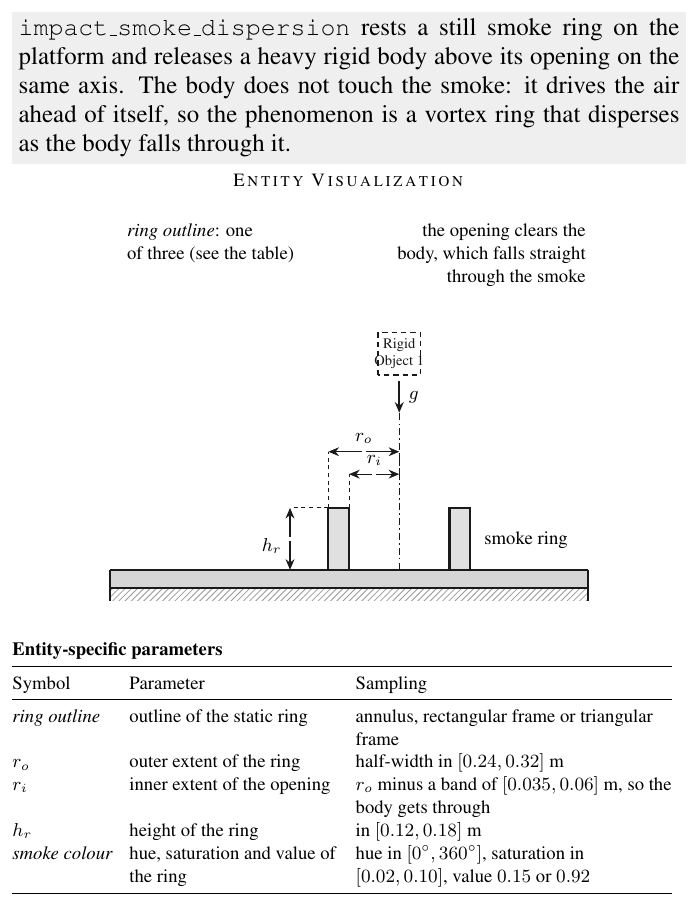}
    \caption{Gas scenarios designed in VidPhysOracle.
    Scene 11: Impact smoke dispersion.}
    \label{fig:scene-impact-smoke}
\end{figure}

\begin{figure}[!t]
    \centering
    \includegraphics[width=1.0\textwidth]{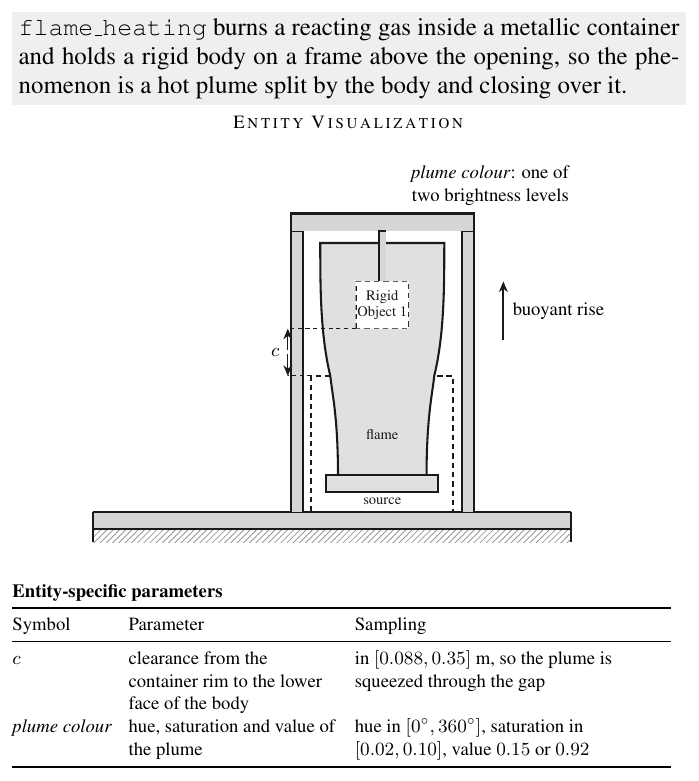}
    \caption{Gas scenarios designed in VidPhysOracle.
    Scene 12: Flame heating.}
    \label{fig:scene-flame-heating}
\end{figure}

Each of the twelve scenarios is documented by a card with three parts:
a brief description of the scene and its target physical behaviour, a schematic
of the released scene, and a table of entity-specific parameters listing every
randomized quantity and its sampling interval or choices. The scenario cards
are grouped by material class: rigid-body scenarios
(Figures~\ref{fig:scene-dominoes}--\ref{fig:scene-rolling-objects}),
soft-body scenarios
(Figures~\ref{fig:scene-soft-pad}--\ref{fig:scene-soft-rope}),
liquid scenarios
(Figures~\ref{fig:scene-water-tank}--\ref{fig:scene-u-connector}),
and gas scenarios
(Figures~\ref{fig:scene-smoke-stack}--\ref{fig:scene-flame-heating}).

All schematics use a shared visual convention. Dashed rectangles denote objects
in the Object List, while grey shapes denote entity-specific fixtures, such as
platforms, ramps, poles, stands, tubes, and frames. The simulated matter itself
(cloth, rope, liquid, or gas) is not an Object and is shown with a light fill and
a label. Double-headed arrows indicate sampled or derived lengths and angles;
thin dashed lines are construction guides; dash-dot lines denote family-fixed
axes; solid arrows indicate driving motion; and curved arrows denote randomly
sampled orientations.

Only entity-level randomization is annotated in the cards. Fixed quantities,
such as stations, outlet bores, or fall gaps, are left out of the schematic as
well as the table, since marking them adds symbols without adding
randomization. Object shape, size, and visual material are randomized by the
Object DSL, while camera viewpoints are specified by Scene DSL presets and are
therefore excluded from the entity-specific parameters.


\clearpage